\documentclass[12pt]{article}
\usepackage[english]{babel}
\usepackage[margin=1in]{geometry}
\usepackage{amsmath,amssymb,amsthm,mathtools,bm}
\usepackage{booktabs,array,float,graphicx,longtable}
\usepackage{algorithm,algorithmic}
\algsetup{linenodelimiter=.,linenosize=\normalsize}

\usepackage[round]{natbib}
\usepackage{xurl,hyperref}
\usepackage{bbm,enumitem,etoolbox}
\usepackage[nopatch=footnote]{microtype}
\usepackage{xcolor}
\usepackage{hyperref}
\hypersetup{colorlinks=true,
            linkcolor=blue,
            anchorcolor=blue,
            citecolor=blue} 
\newtheorem{theorem}{Theorem}[section]
\newtheorem{lemma}{Lemma}[section]
\newtheorem{lemma*}{Lemma}
\newtheorem{remark}{Remark}[section]
\newtheorem{remark*}{Remark}

\newtheorem{definition}{Definition}[section]
\newtheorem{assumption}{Assumption}[section]
\newcommand{\keepresultspace}[1]{\par\begingroup\dimen0=#1\relax\ifdim\dimexpr\pagegoal-\pagetotal\relax<\dimen0\newpage\fi\endgroup}
\newcommand{\E}{\mathbb E}

\newcommand{\1}{\mathbf 1}
\newcommand{\Sspace}{\mathcal S}
\newcommand{\Aspace}{\mathcal A}
\newcommand{\KL}{\operatorname{KL}}
\newcommand{\TV}{\operatorname{TV}}
\newcommand{\Var}{\operatorname{Var}}
\newcommand{\essinf}{\operatorname*{ess\,inf}}
\newcommand{\dd} {\,\mathrm d}
\usepackage{mathrsfs}

\def \cA {{\cal A}}
\def \cB {{\cal B}}

\def \cD {{\cal D}}

\def \cG {{\cal G}}

\def \cN {{\cal N}}
\def \cO {{\cal O}}

\def \cQ {{\cal Q}}

\def \cW {{\cal W}}

\def \bA {\mathbb{A}}
\def \bD {\mathbb{D}}

\def \bE {\mathbb{E}}

\usepackage{titletoc}
 
\author{
Hao Cheng
\thanks{
School of Mathematics and Statistics, Wuhan University, Wuhan, 430072, China. 
Email: haocheng.math@whu.edu.cn
}  
\and
Lican Kang
\thanks{Institute for Math and AI,  Hubei Key Laboratory of Computational Science, and
School of Artificial Intelligence,
Wuhan University, Wuhan, 430072, China. Email: kanglican@whu.edu.cn }
\and
Jerry Zhijian Yang
\thanks{
School of Mathematics and Statistics, and Hubei Key Laboratory of Computational Science, Wuhan University, Wuhan, 430072,  China.
Email: zjyang.math@whu.edu.cn
}
\and
Chen Zhong
\thanks{
School of Mathematics and Statistics, Wuhan University, Wuhan, 430072, China. 
Email: zcmath@whu.edu.cn
}
}
\date{}
\title{Least Squares for Robust Value Function Learning}
\begin{document}
\addtocontents{toc}{\protect\setcounter{tocdepth}{-1}}
\clubpenalty=10000
\widowpenalty=10000
\maketitle

\begin{abstract}
In this work, we study robust optimal action-value function estimation from offline observations on continuous state and action spaces. The unknown transition kernel prevents direct evaluation of the robust Bellman operator. To address this difficulty, we propose a framework that separates conditional transition modeling from robust value learning. A conditional diffusion model learns the nominal transition distribution, and samples from the fitted model are used to construct empirical robust Bellman operators for Kullback--Leibler (KL), total variation (TV), quadratic Wasserstein ($W_2$), and Pearson chi-squared ($\chi^2$) ambiguity sets. We then estimate the corresponding robust optimal action-value functions by minimizing the empirical Bellman residual over a class of  deep neural networks. Our analysis separates the operator estimation error from the statistical and approximation errors of value learning and quantifies how transition estimation error propagates through the robust Bellman operators. 
Under the stated assumptions, we establish nonasymptotic error bounds without assuming Bellman completeness. With suitable sample sizes, we obtain expected Bellman residual risk bounds of order $\widetilde O(n_v^{-\frac{2\alpha}{d_s+d_a+2\alpha}})$ for KL, TV, and $W_2$ ambiguity, and $\widetilde O(n_v^{-\frac{\alpha}{d_s+d_a+2\alpha}})$ for $\chi^2$ ambiguity. Under a concentrability condition, we obtain expected squared $L^2$ estimation error bounds of the same orders. Here,  $n_x$ and $n_v$ are the sample sizes for transition modeling and value learning, respectively, $d_s$ and $d_a$ denote the state and action dimensions, and $\alpha$ is the H\"older smoothness index. For the total offline sample size $\widetilde n=n_x+n_v$, we obtain expected squared $L^2$ estimation error bounds of order $\widetilde O(\widetilde n^{-\frac{2\alpha}{2d_s+d_a+2\alpha}})$ for KL, TV, and $W_2$ ambiguity, and $\widetilde O(\widetilde n^{-\frac{\alpha}{2d_s+d_a+2\alpha}})$ for $\chi^2$ ambiguity. We further establish an information-theoretic lower bound of order $\widetilde n^{-\frac{2\alpha}{d_s+d_a+2\alpha}}$ for robust value estimation.
\end{abstract}
%%%

\section{Introduction}\label{sec:intro}
Robust reinforcement learning (RL) accounts for uncertainty in transition dynamics by optimizing discounted returns against a prescribed family of transition laws. Under state--action rectangular uncertainty, robust Bellman equations provide a dynamic programming characterization of the corresponding optimal value functions \citep{iyengar2005,nilim2005}. When learning relies on a fixed offline dataset, robust Bellman updates must be estimated from observations generated by an unknown nominal transition law \citep{panagantiOffline2022,shiChi2024}. We study this problem on continuous state and action spaces, targeting the robust optimal action-value functions associated with hard Kullback--Leibler (KL), total variation (TV), quadratic Wasserstein ($W_2$), and Pearson $\chi^2$ balls centered at the true nominal transition law.

Understanding the effect of transition estimation is necessary because a distributional approximation guarantee alone does not specify the accuracy of the resulting robust value estimate. Existing analyses address robust learning with a generative simulator \citep{panaganti2022}, offline function approximation \citep{panagantiOffline2022}, and continuous dynamics learned through active simulator queries under a 
reproducing kernel Hilbert space (RKHS) model with additive Gaussian noise \citep{ramesh2024}. For the conditional density setting considered here, the ambiguity geometry determines how errors in the learned law enter the Bellman update. The relevant dual representations involve exponential moments for KL, truncated expectations and a global minimum for TV, transport envelopes for $W_2$, and positive part second moments for Pearson $\chi^2$ \citep{panaganti2022,gao2023,duchi2021uniform}. These nonlinear functionals require separate stability arguments. Quantifying their sensitivity to distribution estimation is therefore essential for relating the accuracy of a learned transition model to the data needed for robust value learning.

A conditional generator offers a way to study this connection: one fitted next-state model can supply samples for different candidate value functions and ambiguity sets while retaining the state coordinates needed for Wasserstein transport. The importance of relating model error to downstream value prediction is also reflected in value-aware model learning \citep{farahmand2017vaml,voelcker2025calibrated}. More directly, \citet{chen2026diffusion} use conditional diffusion models to estimate the nominal Bellman operator and then learn $Q^*$ by empirical Bellman residual minimization. For robust operators, the analysis must control both conditional distribution error and finite generated sample error uniformly over the candidate value class, since the fitted value function depends on the same generated samples. Residual control and value function accuracy must also be distinguished: their relationship requires additional distributional conditions, as illustrated by analyses of Bellman error methods and continuous space policy evaluation \citep{xie2020q,chenqi2022}.

In this work, we develop a conditional diffusion framework for robust optimal action-value estimation under the four ambiguity sets. We learn the nominal transition law from one batch of independent offline transitions, freeze the fitted generator, and construct empirical robust operators using generated next states at the inputs of an independent value batch. We then minimize the squared empirical Bellman residual over bounded ReLU networks. Our analysis separates transition estimation, statistical, and neural approximation errors, yielding nonasymptotic expected residual risk bounds that distinguish the four ambiguity geometries. The approximation argument concerns the fixed target $Q_G^*$ and does not require Bellman completeness; the KL bounds additionally require a positive lower bound on the optimal dual parameter. We state the comparison between the Bellman residual and the value estimation error separately under a coverage condition. Finally, we establish an information-theoretic lower bound for robust value estimation over a broader conditional density class, using the total number of observed transitions as the information budget.

\subsection{Contributions}
The main contributions of this work are as follows.
\begin{itemize}
\item We develop a framework for robust value function estimation. A conditional diffusion model learns the transition distribution, and samples from the fitted model are used to construct empirical robust Bellman operators for KL, TV, $W_2$, and $\chi^2$ ambiguity sets. Substituting these operators into the Bellman residual, we estimate the corresponding robust optimal action-value functions by minimizing the resulting empirical residual over a class of bounded ReLU deep neural networks.
\item We provide theoretical guarantees linking conditional diffusion estimation to robust value function learning. The loss is decomposed into distribution estimation error and value function learning error. The analysis establishes finite sample bounds for the Bellman residual risk and value estimation error across all four ambiguity sets under the stated regularity and concentrability conditions without assuming Bellman completeness, and derives an information-theoretic lower bound for robust value estimation.
\end{itemize}

\subsection{Related work}
\paragraph{Robust RL.}
\citet{iyengar2005,nilim2005} establish robust dynamic programming under rectangular transition uncertainty. Statistical analyses cover TV, $\chi^2$, and KL ambiguity with a generative simulator \citep{panaganti2022}, improved sample complexity bounds for distributionally robust RL \citep{xu2023}, offline KL learning under partial coverage \citep{shiChi2024}, and variance reduced robust Q-learning \citep{wangSi2024}. With function approximation, \citet{panagantiOffline2022} propose robust fitted Q-iteration (RFQI), using dual representations to estimate robust Bellman updates from offline data under concentrability, approximate Bellman completeness, and dual realizability. \citet{panaganti2024phi} study model-free learning with $\phi$-divergence regularization, while \citet{zhang2024soft} connect soft robust and risk sensitive Markov decision processes (MDPs) and analyze an offline estimator with a KL penalty. For continuous state spaces, \citet{ramesh2024} learn nominal dynamics with Gaussian processes and active simulator queries under an RKHS transition-mean model with additive Gaussian noise. \citet{wang2025} study continuous space distributionally robust control with a known controlled recursion and an unknown common disturbance distribution. These works identify the roles of ambiguity geometry, data coverage, and dynamics structure in robust learning. Our setting combines fixed offline observations, an unknown conditional transition density, and prescribed hard KL, TV, $W_2$, and $\chi^2$ balls. We use established dual representations \citep{blanchet2019,gao2023,duchi2021uniform} to quantify the effect of estimating the nominal law on the robust Bellman operator.

\paragraph{Conditional generation and value-aware model learning.}
Denoising score matching and reverse diffusion provide constructions for learning and sampling distributions \citep{vincent2011,song2021score}, with conditional score and conditional distribution guarantees studied by \citet{fu2024conditional}. The closest methodological framework is \citet{chen2026diffusion}, who estimate conditional environment distributions with diffusion models, construct a nominal empirical Bellman operator from generated samples, and estimate $Q^*$ by neural Bellman residual least squares. We adopt their conditional diffusion construction and transition distribution error bound. The robust extension requires controlling nonlinear conditional functionals uniformly over candidate value networks and accounting for finite generated sample error. Value-aware model learning provides another way to connect dynamics estimation to downstream control. \citet{farahmand2017vaml,farahmand2018iter} fit models through losses involving value functions, \citet{grimm2020equivalence} characterize model equivalence through Bellman updates on policy and function classes, and \citet{voelcker2025calibrated} study calibrated value-aware losses for probabilistic environment models. 
Generative robust-control methods include distributionally robust soft actor--critic, which combines learned transitions with hard-KL, entropy-regularized actor--critic learning \citep{cui2026drsac}, and a robust value-aware model learning method with adaptive weighting, which uses robust value-aware model learning and adaptive weighting for offline rollouts \citep{qiao2026romi}. Diffusion has also been applied to value distributions in model-free RL \citep{hu2025value}.
In our method, a single fitted next-state generator is reused across candidate value functions and ambiguity geometries, retaining the state coordinates required by Wasserstein transport. The operator transfer argument can also be applied to other conditional models, such as normalizing flows \citep{papamakarios2021}, when the required distribution error bound is available.

\paragraph{Nonparametric and neural value estimation.}
For fixed policy evaluation on continuous state and action spaces, \citet{chenqi2022} formulate $Q^\pi$ estimation as a nonparametric instrumental variables problem and establish its $L^2$ well-posedness. They derive minimax lower bounds and propose a sieve two-stage least squares estimator that attains the corresponding minimax convergence rates under their regularity conditions.\citet{duan2024kernel} analyze kernel least-squares temporal difference estimation for discounted Markov reward processes, with error bounds depending on the kernel spectrum, effective horizon, and Bellman residual variance, together with lower bounds over suitable model classes. These results clarify how value function regularity and the Bellman equation determine the statistical difficulty of policy evaluation. For optimal control, fitted value iteration propagates regression and approximation errors through successive Bellman updates \citep{munos2008}. \citet{fan2020theoretical} analyze a simplified deep Q-network algorithm by separating neural approximation and statistical errors from geometrically decaying iteration error. \citet{feng2023} develop nonasymptotic theory for over-parameterized deep regression with dependent data and derive oracle inequalities for deep fitted Q-iteration through error propagation. \citet{jiao2025} study deep approximate policy iteration, using ReLU convolutional networks and an unbiased minimax loss for policy evaluation, with statistical and approximation analyses for dependent observations. General ReLU regression theory also supplies approximation and risk bounds under smoothness and compositional structure \citep{schmidthieber2020}. A related line of work estimates Bellman errors directly. \citet{xie2020q} compare minimax squared and average Bellman error objectives, examining double sampling, distribution mismatch, and error propagation in batch RL. \citet{zanette2022orthogonalization} enforce Bellman residual conditions over a test-function class and obtain guarantees for offline policy evaluation and optimization, including linear-function settings without Bellman closure. These analyses highlight that the loss, approximation class, and coverage conditions jointly determine what a residual estimate can guarantee. Our analysis treats the robust optimal fixed point $Q_G^*$ through a learned conditional transition law. It controls the error of the generated sample robust operator uniformly over the value class and combines this with the statistical error of residual minimization and approximation of $Q_G^*$. The approximation term concerns the fixed target $Q_G^*$, while translating residual risk into value error requires the additional conditions stated in our value estimation results.

\subsection{Paper organization}
The remainder of this paper is organized as follows. Section~\ref{sec:prelim} introduces the robust MDP framework, the sampling scheme, and the function classes and notation used throughout the paper. Section~\ref{sec:method} presents the conditional diffusion estimator and the resulting empirical robust Bellman operators, followed by value function estimation through residual least squares. Section~\ref{sec:theory} states the assumptions and establishes bounds for the Bellman residual risk, its relation to the value estimation error, the resulting convergence rates, and an information-theoretic lower bound. Section~\ref{sec:sketches} outlines the proofs of these results, and Section~\ref{sec:conclusion} concludes the paper. The appendices provide the detailed proofs and auxiliary lemmas.

\section{Preliminaries}\label{sec:prelim}
In this section, we first introduce the robust MDP framework, the four uncertainty sets and their Bellman equations, and the sampling scheme in Section~\ref{sub:targets}. Section~\ref{sub:functions} defines the ReLU network classes, H\"older classes, and admissible distributions used in the analysis. Section~\ref{sub:notations} collects the notation for norms, probability distances, and asymptotic comparisons.

\subsection{Robust MDPs}\label{sub:targets}
A discounted Markov decision process is specified by $(\Sspace,\Aspace,P,r,\gamma)$. Here $\Sspace=[0,1]^{d_s}$ and $\Aspace=[0,1]^{d_a}$ are continuous state and action spaces, $P$ is the transition probability kernel, $r$ is the reward, and $\gamma\in(0,1)$ is the discount factor. Write $\mathcal Z=\Sspace\times\Aspace$, $z=(s,a)$, and $d=d_s+d_a$, with $d_s,d_a\ge1$. The unknown nominal conditional distribution $P_z=P(\cdot| s,a)$ generates the observed next states at $(s,a)$. For every measurable state set $E$, the map $(s,a)\mapsto P(E| s,a)$ is measurable. The CDM in Section~\ref{sub:direct-cdm} estimates these conditional distributions. The reward $r:\Sspace\times\Aspace\to[0,R_{\max}]$ is known, where $R_{\max}>0$. 
A stationary Markov policy $\pi(\dd a| s)$ assigns an action distribution to each state. Starting from $(S_0,A_0)=(s,a)$, the process follows
\[
 S_{t+1}\sim P(\cdot| S_t,A_t),~~ t\ge0,
 ~~ A_t\sim\pi(\cdot| S_t),~~ t\ge1.
\]
Its nominal action value is the expected discounted cumulative reward
\[
 Q^\pi(s,a)=\mathbb E_{P,\pi}\left[
 \sum_{t=0}^\infty\gamma^t r(S_t,A_t)
  | S_0=s,A_0=a\right].
\]
The subscripts $P$ and $\pi$ indicate the transition kernel and policy governing the trajectory. All nominal and robust action values lie in $[0,\frac{R_{\max}}{1-\gamma}]$. For each state--action pair $z$, we define four uncertainty sets for the nominal transition distribution, with a common radius $0<\rho<1$:
\[
 \begin{aligned}
 \mathcal U_K(P_z)&=\{\widetilde P_z:\KL(\widetilde P_z\Vert P_z)\le\rho\},\\
 \mathcal U_T(P_z)&=\{\widetilde P_z:\TV(\widetilde P_z,P_z)\le\rho\},\\
 \mathcal U_W(P_z)&=\{\widetilde P_z:W_2(\widetilde P_z,P_z)\le\rho\},\\
 \mathcal U_C(P_z)&=\{\widetilde P_z:\chi^2(\widetilde P_z\Vert P_z)\le\rho\}.
 \end{aligned}
\]
These are separate robust problems; the common radius symbol does not identify their physical units. KL and $\chi^2$ require absolute continuity relative to the nominal distribution. TV and $W_2$ allow alternative distributions on the entire continuous state cube. The same definitions apply to any nominal probability law $\mu$ on $\Sspace$ in place of $P_z$.

An admissible transition kernel $\widetilde P$ satisfies $\widetilde P_z=\widetilde P(\cdot| s,a)\in\mathcal U_G(P_z)$ for every $z$. The conditional distributions can vary independently across state--action pairs, which is state--action rectangular uncertainty. For $G\in\{K,T,W,C\}$ and a fixed policy $\pi$, define
\[
 Q_G^\pi(s,a)=\inf_{\substack{\widetilde P:\ \widetilde P_z\in\mathcal U_G(P_z)\\
                         \text{for all }z\in\mathcal Z}}
 \mathbb E_{\widetilde P,\pi}\left[
 \sum_{t=0}^\infty\gamma^t r(S_t,A_t)
  | S_0=s,A_0=a\right].
\]
The infimum is taken over transition probability kernels, with $S_{t+1}\sim\widetilde P(\cdot| S_t,A_t)$ and subsequent actions drawn from $\pi$. The robust optimal action value is $Q_G^*(s,a)=\allowbreak\sup_\pi\allowbreak Q_G^\pi(s,a)$.
 By state--action rectangularity, for every $G\in\{K,T,W,C\}$, we have the primal robust policy Bellman equation
\[
 Q_G^\pi(z)=r(z)+\gamma\inf_{\widetilde P_z\in\mathcal U_G(P_z)}\int_{\Sspace}\int_{\Aspace}Q_G^\pi(y,a')\pi(\dd a'| y)\widetilde P_z(\dd y).
\]
The primal robust optimal Bellman equation is
\[
 Q_G^*(z)=r(z)+\gamma\inf_{\widetilde P_z\in\mathcal U_G(P_z)}\int_{\Sspace}\max_{a'\in\Aspace}Q_G^*(y,a')\widetilde P_z(\dd y).
\]
Each infimum ranges over a conditional transition law at the current pair $z=(s,a)$. The known current reward is unchanged by this transition uncertainty.
For a nominal probability law $\mu$ and bounded measurable continuation $v$, define the scalar robust functional
\[
 \mathcal R_{G,\mu}v=\inf_{\widetilde\mu\in\mathcal U_G(\mu)}\widetilde\mu v.
\]
 The optimal robust Bellman operator is
\[
 \mathcal T_{G,P}Q(z)=r(z)+\gamma\mathcal R_{G,P_z}
 \left[\max_{a'\in\Aspace}Q(\cdot,a')\right],
 ~~ Q_G^*=\mathcal T_{G,P}Q_G^*.
\]
For continuous $0\le v\le B$, the robust functional has the dual forms
\begin{equation}\label{eq:duals}
\begin{aligned}
\mathcal R_{K,\mu}v
&=\sup_{0\le\lambda\le B/\rho}
 \{-\lambda\log\left(\mu e^{-v/\lambda}\right)-\rho\lambda\},\\
\mathcal R_{T,\mu}v
&=\sup_{0\le t\le B}
 \{\mu\min(v,t)-\rho(t-\min_{\Sspace}v)\},\\
\mathcal R_{W,\mu}v
&=\sup_{0\le\lambda\le B/\rho^2}
 \left\{\mu\left[\min_{x\in\Sspace}
       \{v(x)+\lambda\|x-\cdot\|^2\}\right]-\rho^2\lambda\right\},\\
\mathcal R_{C,\mu}v
&=\sup_{0\le t\le B(1+\rho^{-1/2})}
 \left\{t-\sqrt{(1+\rho)\mu\{[t-v]_+^2\}}\right\}.
\end{aligned}
\end{equation}
The KL objective at $\lambda=0$ is defined by its right hand limit, including when the nominal law $\mu$ has atoms. The TV dual uses the global minimum over the state space, and Wasserstein destinations range over the original continuous state cube. 
Proofs of the four dual representations for nominal laws with or without densities are given in Appendix~\ref{app:implementation}.

Substituting $\mu=P_z$ in \eqref{eq:duals}, we obtain the dual policy Bellman equations below. The nominal next state is integrated as $P_z(\dd y)$ throughout; $x$ denotes a possible destination under TV or $W_2$ ambiguity. The policy formulas apply when the displayed action average is continuous; the primal equation remains valid for a general measurable policy.
\begingroup
\allowdisplaybreaks[1]
\begin{align*}
Q_K^\pi(z)&=r(z)+\gamma\sup_{0\le\lambda\le B/\rho}\Biggl\{-\lambda\log\left(\int_{\Sspace}\exp\left[-\frac1\lambda\int_{\Aspace}Q_K^\pi(y,a')\pi(\dd a'| y)\right]P_z(\dd y)\right)-\rho\lambda\Biggr\},\\
Q_T^\pi(z)&=r(z)+\gamma\sup_{0\le t\le B}\Biggl\{\int_{\Sspace}\min\left\{\int_{\Aspace}Q_T^\pi(y,a')\pi(\dd a'| y),t\right\}P_z(\dd y)\\*
&~~-\rho\left[t-\min_{x\in\Sspace}\int_{\Aspace}Q_T^\pi(x,a')\pi(\dd a'| x)\right]\Biggr\},\\
Q_W^\pi(z)&=r(z)+\gamma\sup_{0\le\lambda\le B/\rho^2}\Biggl\{\int_{\Sspace}\min_{x\in\Sspace}\left\{\int_{\Aspace}Q_W^\pi(x,a')\pi(\dd a'| x)+\lambda\|x-y\|^2\right\}P_z(\dd y)-\rho^2\lambda\Biggr\},\\
Q_C^\pi(z)&=r(z)+\gamma\sup_{0\le t\le B(1+\rho^{-1/2})}\Biggl\{t-\sqrt{(1+\rho)\int_{\Sspace}\left[t-\int_{\Aspace}Q_C^\pi(y,a')\pi(\dd a'| y)\right]_+^2P_z(\dd y)}\Biggr\}.
\end{align*}
\endgroup
We further assume that, at each state--action pair, the KL dual problems for the fitted and optimal value functions under the true and learned transition laws admit maximizers in $[\lambda_0,\frac{B}{\rho}]$, where $\lambda_0>0$ is independent of the sample sizes. By \eqref{eq:duals}, we obtain the optimal Bellman equations
\begin{align*}
Q_K^*(z)&=r(z)+\gamma\sup_{\lambda_0\le\lambda\le B/\rho}\Biggl\{-\lambda\log\left(\int_{\Sspace}\exp\left[-\frac1\lambda\max_{a'\in\Aspace}Q_K^*(y,a')\right]P_z(\dd y)\right)-\rho\lambda\Biggr\},\\
Q_T^*(z)&=r(z)+\gamma\sup_{0\le t\le B}\Biggl\{\int_{\Sspace}\min\left\{\max_{a'\in\Aspace}Q_T^*(y,a'),t\right\}P_z(\dd y)-\rho\left[t-\min_{x\in\Sspace}\max_{a'\in\Aspace}Q_T^*(x,a')\right]\Biggr\},\\
Q_W^*(z)&=r(z)+\gamma\sup_{0\le\lambda\le B/\rho^2}\Biggl\{\int_{\Sspace}\min_{x\in\Sspace}\left\{\max_{a'\in\Aspace}Q_W^*(x,a')+\lambda\|x-y\|^2\right\}P_z(\dd y)-\rho^2\lambda\Biggr\},\\
Q_C^*(z)&=r(z)+\gamma\sup_{0\le t\le B(1+\rho^{-1/2})}\Biggl\{t-\sqrt{(1+\rho)\int_{\Sspace}\left[t-\max_{a'\in\Aspace}Q_C^*(y,a')\right]_+^2P_z(\dd y)}\Biggr\}.
\end{align*}
The positive part in the $\chi^2$ formulas enforces nonnegative densities relative to the nominal law.
%%%
Under Assumption~\ref{ass:direct-cdm}, the true robust Bellman operators map $C(\mathcal Z;[0,B])$ into itself. By Lemma~\ref{lem:nonexpansive} and the contraction mapping theorem, each operator has a unique fixed point $Q_G^*$, which is the corresponding robust optimal action-value function.
Using the reward bound $0\le r\le R_{\max}$  and $0< \gamma<1$, we obtain $0\le Q_G^*(z)\le B=\frac{R_{\max}}{1-\gamma}$ for every $z\in\mathcal Z$ and $G\in\{K,T,W,C\}$.

\begin{assumption}[Covered independent batches]\label{ass:coverage}
 The model and value batches used in Sections~\ref{sub:direct-cdm} and \ref{sub:residual-ls}, respectively, are denoted by
$\bD_x=\{(Z_i^x,Y_i^x)\}_{i=1}^{n_x},\bD_v=\{(Z_i^v,Y_i^v)\}_{i=1}^{n_v}.$
They satisfy
$\bD_x\perp\bD_v.$
\end{assumption}

Within each batch, transitions are independent and identically distributed. The state--action inputs in both batches have the same design density $g$ on $\mathcal Z$, with $0<g_0\le g\le g_1<\infty$, and the $L^2$ loss uses this design measure. 

\subsection{Deep Neural Networks and Additional Definitions}\label{sub:functions}
Let $p,q\ge1$ and $L\ge1$ be integers. A ReLU DNN with $L$ hidden layers is a function $N_\theta:\mathbb R^p\to\mathbb R^q$ of the form
$$N_\theta(x)=A_L\circ\sigma\circ A_{L-1}\circ\cdots\circ\sigma\circ A_0(x),~~A_j(x)=W_jx+b_j,$$
where $\sigma(x)=\max\{x,0\}$ acts componentwise. For layer widths $(h_0,\ldots,h_{L+1})$ with $h_0=p$ and $h_{L+1}=q$, the weights and biases satisfy $W_j\in\mathbb R^{h_{j+1}\times h_j}$ and $b_j\in\mathbb R^{h_{j+1}}$ for $j=0,\ldots,L$. The parameter vector $\theta$ collects all entries of $\{(W_j,b_j)\}_{j=0}^L$.
The network width is $w_\theta=\max\limits_{1\le j\le L}h_j$. We measure its size by the number of nonzero parameters and its parameter magnitude by
$$\begin{aligned}
\|\theta\|_0&=\sum_{j=0}^L\bigl(\|\operatorname{vec}(W_j)\|_0+\|b_j\|_0\bigr),\\
\|\theta\|_\infty&=\max_{0\le j\le L}\max\bigl\{\|\operatorname{vec}(W_j)\|_\infty,\|b_j\|_\infty\bigr\},
\end{aligned}$$
where $\operatorname{vec}$ denotes columnwise vectorization and $\|\cdot\|_0$ counts nonzero entries.

In this paper, we use $(\mathcal C,\mathcal B,\mathcal D,\mathcal W)$ to specify upper bounds on the size, weight magnitude, depth, and width of a ReLU DNN, respectively, where $\mathcal C,\mathcal D,\mathcal W\in\mathbb N_+$ and $\mathcal B>0$. The corresponding constraints are $\|\theta\|_0\le\mathcal C,~~\|\theta\|_\infty\le\mathcal B,~~L\le\mathcal D,~~w_\theta\le\mathcal W.$ We denote the corresponding class of ReLU DNNs by $\mathcal G(\mathcal C,\mathcal B,\mathcal D,\mathcal W)$. The conditional score network has input dimension $1+d_s+d$ and output dimension $d_s$, whereas the value network has input dimension $d$ and scalar output. These networks represent the conditional score in Section~\ref{sub:direct-cdm} and the value functions in the class $\mathcal Q$ in Section~\ref{sub:residual-ls}.

\begin{definition}[H\"older class]
Fix a compact rectangle $\Omega\subset\mathbb R^p$ and a radius $\Sigma>0$. For $\alpha=k+u>0$, where $k\in\mathbb N_0$ and $u\in(0,1]$, the H\"older class on $\Omega$ is
$$\mathcal H^\alpha(\Omega,\Sigma)=\left\{f\in C^k(\Omega):\begin{aligned}&\max_{|\xi|\le k}\|\partial^\xi f\|_{\infty,\Omega}\le\Sigma,\\&\max_{|\xi|=k}\sup_{x,x'\in\Omega: x\ne x'}\frac{|\partial^\xi f(x)-\partial^\xi f(x')|}{\|x-x'\|^u}\le\Sigma\end{aligned}\right\}.$$
Here,  $\|f\|_{\infty,\Omega}=\sup\limits_{x\in\Omega}|f(x)|$, $\xi\in\mathbb N_0^p$ is a multi-index, and $\partial^0f=f$. 
\end{definition}

\begin{definition}[Admissible distributions]
A distribution $\xi\in\mathcal M(\Sspace\times\cA)$ is called admissible if there exist $h\geq1$, a sequence of possibly randomized policies $\pi_t$, and measurable transition kernels $P_t$ satisfying $P_t(\cdot| s,a)\in\mathcal U_G(P(\cdot| s,a))$ such that $\xi$ is the distribution of $(S_h,A_h)$ generated by $S_1\sim\nu$, $A_t\sim\pi_t(\cdot| S_t)$, and $S_{t+1}\sim P_t(\cdot| S_t,A_t)$. Here,  $\mathcal U_G(P(\cdot| s,a))$ denotes the prescribed ambiguity set centered at $P(\cdot| s,a)$. Denote the collection of admissible distributions by $\mathfrak M$.
\end{definition}

\subsection{Notations}\label{sub:notations}
For vectors, $\|x\|$ and $\|x\|_\infty=\max\limits_j|x_j|$ denote the Euclidean and maximum norms, respectively. For square-integrable scalar functions, set $\|f\|_{L^2(g)}^2=\int_{\mathcal Z}|f(z)|^2g(z)\dd z$. Let $\cN(\mathcal F,\eta,\|\cdot\|_\infty)$ be the minimum cardinality of a uniform $\eta$-net of $\mathcal F$. For a probability law $\mu$, write $\mu f=\int f\dd\mu$, and let $\delta_x$ and $\mu^{\otimes n}$ denote the point mass at $x$ and the $n$-fold product of $\mu$, respectively. An unindexed $\mathbb E$ averages over all randomness in its argument. Write $\mu\ll\nu$ for absolute continuity and $\operatorname*{ess inf}_\mu f$ for the $\mu$-essential infimum of $f$. For laws $\mu,\nu$ on the same space, define $\KL(\mu\Vert\nu)=\int\log(\frac{\dd\mu}{\dd\nu})\dd\mu$, $\TV(\mu,\nu)=\sup_E|\mu(E)-\nu(E)|$, $\chi^2(\mu\Vert\nu)=\int(\frac{\dd\mu}{\dd\nu}-1)^2\dd\nu$, and $W_2(\mu,\nu)^2=\inf\mathbb E\|X-Y\|^2$. Write $|\xi|=\sum_j\xi_j$ and $\partial_z^\xi=\partial_{z_1}^{\xi_1}\cdots\partial_{z_d}^{\xi_d}$. Let $\nabla_x$ denote the gradient with respect to $x$ and $C_c^\infty$ the space of compactly supported smooth functions. Write $[x]_+=\max(x,0)$ and $a\wedge b=\min(a,b)$. Let $\1\{E\}$ denote the indicator of $E$, and let $\lfloor x\rfloor$ and $\lceil x\rceil$ denote the floor and ceiling of $x$. The function $\operatorname{CLIP}(x,a,b)$ projects each coordinate onto $[a,b]$, and $I_k$ is the $k$-dimensional identity matrix. For nonnegative quantities $a$ and $b$, we write $a=O(b)$ or $a\lesssim b$ if $a\le Cb$, and $a=\Omega(b)$ or $a\gtrsim b$ if $a\ge cb$, for constants $C,c>0$ independent of the relevant sample sizes. Write $a\asymp b$ if $a\lesssim b$ and $a\gtrsim b$.

\section{Methodology}\label{sec:method}
The robust Bellman equation suggests estimating $Q_G^*$ by minimizing
\[
\mathcal L_G(Q):=\|Q-\mathcal T_{G,P}Q\|_{L^2(g)}^2,
\]
which vanishes at the robust optimal action-value function. The unknown transition kernel prevents direct evaluation of this loss. 
In our proposed method, we use conditional diffusion models  to estimate the unknown nominal transition distribution and construct the corresponding learned robust Bellman operator in Section~\ref{sub:direct-cdm}. We then estimate the robust optimal action-value function   by residual least squares in  Section~\ref{sub:residual-ls}.  

\subsection{Nominal transition distribution learning}\label{sub:direct-cdm}
Split independent observed transitions into a model batch $(Z_i^x,Y_i^x)_{i=1}^{n_x}$ and a value batch $(Z_i^v,Y_i^v)_{i=1}^{n_v}$. In each batch, the state--action pair $Z=(S,A)$ is sampled from the design distribution $g(z)\dd z$ on $\mathcal Z=\Sspace\times\Aspace$. Conditional on $z=(s,a)$, the next state $Y=S'$ is sampled from the nominal transition law $P_z=P(\cdot| z)$.
%%%
The CDM learns the nominal transition distribution from the model batch by denoising score matching. Value learning uses only the covariates of its independent batch.
%%%
Write $P_z(\dd y)=p(y| z)\dd y$. For $Y| Z=z\sim P_z$, the forward
Ornstein--Uhlenbeck process has conditional marginal
\[
 Y_t=a_tY+b_t\xi,~~
 a_t=e^{-2t},~~ b_t^2=1-e^{-4t},~~
 \xi\sim N(0,I_{d_s}).
\]
For $t>0$, let $p_t(x| z)$ denote the conditional density of the perturbed next state $Y_t$ at $x\in\mathbb R^{d_s}$ given $Z=z$. Taking $\xi$ independent of $(Y,Z)$ and conditioning on $Y$, we obtain
$$p_t(x| z)=\frac{1}{(2\pi b_t^2)^{d_s/2}}\int_{\Sspace}\exp\left(-\frac{\|x-a_ty\|^2}{2b_t^2}\right)p(y| z)\dd y.$$
The corresponding conditional score is
$s^*(t,x,z)=\nabla_x\log p_t(x| z)$. A vector-valued ReLU network
$s_\theta(t,x,z)$ estimates this score directly. 
We use the ReLU score class $\mathcal F_{\mathrm{score}}$ from \citet[Theorem~4.1]{chen2026diffusion},
which is given in Remark \ref{rem:cdm-parameters}.
Given independent physical transitions $(Z_i^x,Y_i^x)_{i=1}^{n_x}$,
draw i.i.d. auxiliary pairs with independent time and noise components $(u_j,\xi_j)_{j=1}^{m_x}$ independently of the data,
with $u_j\sim\operatorname{Unif}[\varepsilon,T-\varepsilon]$ and
$\xi_j\sim N(0,I_{d_s})$. 
We denote this auxiliary sample by $\bA=\{(u_j,\xi_j)\}_{j=1}^{m_x}$ and use the same pairs for all physical observations. Define the score estimator by
\begin{equation}\label{eq:direct-dsm}
 \widehat s\in\arg\min_{s\in\mathcal F_{\mathrm{score}}}
 \frac1{n_xm_x}\sum_{i=1}^{n_x}\sum_{j=1}^{m_x}
 \left\|s(u_j,a_{u_j}Y_i^x+b_{u_j}\xi_j,Z_i^x)
                                  +\frac{\xi_j}{b_{u_j}}\right\|^2.
\end{equation}
The auxiliary draws approximate the denoising objective. 
For a conditioning pair $z$, initialize $X_0\sim N(0,I_{d_s})$.
On $\varepsilon=t_0<\cdots<t_{N_t}=T-\varepsilon$, apply
\begin{equation}\label{eq:direct-em}
 \begin{aligned}
 X_{k+1}&=X_k+
   \{2X_k+4\widehat s(T-t_k,X_k,z)\}\Delta_k
                  +2\sqrt{\Delta_k} \zeta_k,\\
 \Delta_k&=t_{k+1}-t_k,~~
 \zeta_k\overset{\mathrm{i.i.d.}}\sim N(0,I_{d_s}).
 \end{aligned}
\end{equation}
The generated next state is $\widehat Y=\operatorname{CLIP}(X_{N_t},0,1)$,
and $\widehat P_z$ denotes the learned nominal transition distribution. The fitted score DNN and reverse sampler jointly define a conditional next-state generator whose law is used for every candidate value function and all four ambiguity geometries.

\subsection{Robust Bellman residual minimization}\label{sub:residual-ls}
The conditional generator learned in Section~\ref{sub:direct-cdm} provides next-state samples for value learning. For a fixed state--action pair $z=(s,a)$ and an integer $n\ge1$, we draw $\widehat Y_1,\ldots,\widehat Y_n$ independently from $\widehat P_z$ and hold them fixed across all candidate $Q$-functions at that input. Write $V_Q(y)=\max\limits_{a'\in\Aspace}Q(y,a')$. Using \eqref{eq:duals} and the known reward $r(z)$, we define the empirical robust Bellman operators by
\begin{equation}\label{eq:estimated-operator}
\begin{aligned}
\widehat{\mathcal T}_KQ(z)&=r(z)+\gamma\sup_{\lambda_0\le\lambda\le B/\rho}\left\{-\lambda\log\left(\frac1n\sum_{j=1}^n e^{-V_Q(\widehat Y_j)/\lambda}\right)-\rho\lambda\right\},\\
\widehat{\mathcal T}_TQ(z)&=r(z)+\gamma\sup_{0\le t\le B}\left\{\frac1n\sum_{j=1}^n\min\{V_Q(\widehat Y_j),t\}-\rho\left(t-\min_{y\in\Sspace}V_Q(y)\right)\right\},\\
\widehat{\mathcal T}_WQ(z)&=r(z)+\gamma\sup_{0\le\lambda\le B/\rho^2}\left\{\frac1n\sum_{j=1}^n\min_{y\in\Sspace}\{V_Q(y)+\lambda\|y-\widehat Y_j\|^2\}-\rho^2\lambda\right\},\\
\widehat{\mathcal T}_CQ(z)&=r(z)+\gamma\sup_{0\le t\le B(1+\rho^{-1/2})}\left\{t-\sqrt{\frac{1+\rho}{n}\sum_{j=1}^n[t-V_Q(\widehat Y_j)]_+^2}\right\}.
\end{aligned}
\end{equation}
The TV state minimum and $W_2$ destination optimization range over the entire state cube, and we evaluate the dual extrema exactly for each candidate $Q$. By Lemma~\ref{lem:nonexpansive}, we have $\|\widehat{\mathcal T}_GQ-\widehat{\mathcal T}_GQ'\|_\infty\le\gamma\|Q-Q'\|_\infty$ for each $G$.
With this empirical robust Bellman operator fixed, we estimate $Q_G^*$ by minimizing its squared empirical residual over a class $\mathcal Q$ of scalar-valued ReLU DNNs on $\mathcal Z$. We restrict $\mathcal Q$ to functions satisfying $0\le Q(z)\le \frac{R_{\max}}{1-\gamma}$ for every $z\in\mathcal Z$.
%%%%
For each $G\in\{K,T,W,C\}$, we use the same frozen conditional model and generated samples, and define the residual loss
$$\overline{\mathcal L}_G(Q):=\|Q-\widehat{\mathcal T}_GQ\|_{L^2(g)}^2.$$
We estimate $Q_G^*$ by minimizing the corresponding empirical loss
\begin{equation}\label{eq:residual-ls}
\widehat Q_G\in\arg\min_{Q\in\mathcal Q}\widehat{\mathcal L}_G(Q),~~\widehat{\mathcal L}_G(Q):=\frac{1}{n_v}\sum_{i=1}^{n_v}[Q(Z_i^v)-\widehat{\mathcal T}_GQ(Z_i^v)]^2.
\end{equation}
The criterion uses the covariates of the independent value batch and the frozen empirical operators in \eqref{eq:estimated-operator}. The fitted model and generated samples are shared by all $Q\in\mathcal Q$.

\begin{algorithm}[H]
\caption{Robust Bellman residual least squares}
\label{alg:main}
\begin{algorithmic}[1]
\REQUIRE $\bD_x,\bD_v$, $\rho$, $n$.
\STATE Fit and freeze the score DNN on $\bD_x$ by denoising score matching.
\STATE Generate and fix $n$ next states per state--action pair in $\bD_v$.
\FOR{$G\in\{K,T,W,C\}$}
\STATE Compute $\widehat Q_G$ by \eqref{eq:residual-ls}.
\ENDFOR
\ENSURE $\widehat Q_K,\widehat Q_T,\widehat Q_W,\widehat Q_C$.
\end{algorithmic}
\end{algorithm}

\section{Theory}\label{sec:theory}\label{sub:theory-assumptions}
This section presents the main theoretical results. Theorem~\ref{thm:main-loss} bounds the Bellman residual risk. Theorem~\ref{thm:main-value} establishes value estimation error bounds by combining the Bellman residual risk bounds with a comparison between the residual and the value estimation error. Theorem~\ref{thm:main-lower} establishes an information-theoretic lower bound for value estimation.
%%%
We adopt the observation scheme in Assumption~\ref{ass:coverage} and impose the following regularity conditions on the conditional transition density.
\begin{assumption}[Conditional diffusion regularity]\label{ass:direct-cdm}
Let $Z\sim g(z)\dd z$ on $[0,1]^d$ and
$Y| Z=z\sim P_z$ on $[0,1]^{d_s}$.
For fixed $\alpha>0$, the density satisfies:
\begin{enumerate}[label=(\roman*)]
\item There exist constants $0<B_l\le B_u<\infty$ such that $B_l\le p(y|z)\le B_u$ for all $(y,z)\in[0,1]^{d_s+d}$.
\item For some $\Sigma>0$, the conditional density $p$ belongs to the H\"older class $\mathcal H^\alpha([0,1]^{d_s+d},\Sigma)$.
\item For some $a_0\in(0,1/2)$, the restriction of $p$ to  $([0,1]^{d_s}\setminus[a_0,1-a_0]^{d_s})\times[0,1]^d$ has a Whitney extension in $\mathcal H^{3\alpha+2}([-1,1]^{d_s}\times[0,1]^d,\Sigma_0)$.
\item For every multi-index $\xi\in\mathbb N_0^d$ with
$|\xi|\le\lfloor6\alpha+3\rfloor+1$,
$\partial_z^\xi p(y| z)$ exists and is uniformly bounded by a fixed
constant $B_\xi$ on $[0,1]^{d_s+d}$.
\end{enumerate}
\end{assumption}

\begin{assumption}[H\"older regularity]\label{ass:Q-smoothness}
For each $G\in\{K,T,W,C\}$, the robust optimal action-value function $Q_G^*$ belongs to the H\"older class $\mathcal H^\alpha(\mathcal Z)$.
\end{assumption}
\begin{remark}
The four parts of Assumption~\ref{ass:direct-cdm} correspond to the conditional density regularity conditions in \citet[Assumptions~4.1--4.4]{chen2026diffusion}. Part~(i) bounds the density away from zero and infinity on the normalized state space; compact support and two-sided density bounds also appear in the unconditional setting of \citet[Assumption~2.4]{oko2023minimax}. Part~(ii) controls H\"older smoothness jointly in the next-state and the state--action pair. Joint H\"older regularity is also imposed in \citet[Assumption~3.1]{fu2024conditional}, whose target variable has an unbounded domain and satisfies a light-tail condition. Part~(iii) imposes additional smoothness near the next-state boundary for score approximation. Part~(iv) controls higher-order derivatives in the conditioning variable.  
%%%
Assumption~\ref{ass:Q-smoothness} specifies the H\"older smoothness of the true robust optimal action-value functions in the state--action variable. 
\end{remark}

\begin{remark}[CDM parameter choices]
\label{rem:cdm-parameters}
Under Assumption~\ref{ass:direct-cdm}, choose the parameters as in \citet[Lemma~4.2 and Theorem~4.1]{chen2026diffusion}:
$$N=\lfloor n_x^{\frac{1}{2d_s+d_a+2\alpha}}\rfloor+1,~~\varepsilon=N^{-\frac{2\alpha}{\alpha\wedge1}},~~T=\alpha\log N,~~m_x=\lceil n_x^{\frac{(2d_s+d_a+12\alpha)(\alpha\wedge1)+4\alpha}{(2d_s+d_a+2\alpha)(\alpha\wedge1)}}\rceil.$$
%%%
Let $\mathcal F_{\mathrm{score}}\subset\cG(\mathcal C,\mathcal B,\mathcal D,\mathcal W)$ consist of score networks satisfying
$$\|s(t,\cdot,\cdot)\|_\infty\lesssim \frac{\sqrt{\log N}}{b_t},~~s(t,x,z)=s(t,\operatorname{CLIP}(x,-C_0,C_0),z)$$
for $(t,x,z)\in[\varepsilon,T-\varepsilon]\times\mathbb R^{d_s}\times\mathcal Z$, where $C_0=c_0\sqrt{\log N}$ and $c_0>0$ are fixed sufficiently large constants. The network parameters satisfy $\mathcal D=\mathcal O(\log^4N)$, $\mathcal W=\mathcal O(N^{2d_s+d_a}\log^7N)$, $\mathcal C=\mathcal O(N^{2d_s+d_a}\log^9N)$, and $\mathcal B=\exp(\mathcal O(\log^4N))$.
%%%
Following \citet[Lemma~4.4 and Remark~4.3]{chen2026diffusion}, set $\mathcal L_N:=\sqrt{d_s(1+d_s)}\mathcal B^{\mathcal D+1}\mathcal W^{\mathcal D}$ and define
$$\Delta_{n_x}:=\frac{N^{-2\alpha}}{(\log N)^{21}(\mathcal L_N^2+N^{8\alpha+\frac{4\alpha}{\alpha\wedge1}})}.$$
Choose the Euler grid so that its step sizes $\Delta_k=t_{k+1}-t_k$ satisfy
$$\max\limits_{0\leq k<N_t}\Delta_k=\mathcal O(\min\{\Delta_{n_x},n_x^{-\frac{10\alpha(\alpha\wedge1)+4\alpha}{(2d_s+d_a+2\alpha)(\alpha\wedge1)}}\}).$$
\end{remark}
Combining the results of \citet{chen2026diffusion} with direct calculations, we obtain the following theorem under the above assumptions.

\begin{theorem}\label{thm:main-loss}
Suppose that Assumptions~\ref{ass:coverage} and~\ref{ass:direct-cdm}--\ref{ass:Q-smoothness} hold and the CDM parameters are chosen as in Remark~\ref{rem:cdm-parameters}. For each $G\in\{K,T,W,C\}$, let $\cQ$ be a class of ReLU networks with size $\mathcal C=\cO(n_v^{\frac{d_s+d_a}{d_s+d_a+2\alpha}}\log^5n_v)$, depth $\cD=\cO(\log n_v)$, width $\cW=\cO(n_v^{\frac{d_s+d_a}{d_s+d_a+2\alpha}}\log^3n_v)$, and weight bound $\cB=\cO(n_v^{\frac{d_s+d_a}{d_s+d_a+2\alpha}})$. Then, for $n=\Omega(n_v)$, we have
\begin{align*}
&\mathbb{E}_{\bD_x,\bD_v,\bA}\big[\mathcal L_G(\widehat Q_G)-\mathcal L_G(Q_G^*)\big]\\
&\lesssim
\begin{cases}
\displaystyle\frac{R_{\max}^2}{\rho^4(1-\gamma)^2}(n_v^{-\frac{2\alpha}{d_s+d_a+2\alpha}}\log^7n_v+n_x^{-\frac{2\alpha}{2d_s+d_a+2\alpha}}\log^{19}n_x), & G=T,W,\\[3mm]
\displaystyle\frac{(1+\rho)R_{\max}^2}{\rho(1-\gamma)^2}(n_v^{-\frac{2\alpha}{d_s+d_a+2\alpha}}\log^7n_v+n_x^{-\frac{\alpha}{2d_s+d_a+2\alpha}}\log^{\frac{19}{2}}n_x), & G=C,\\[3mm]
\displaystyle\frac{R_{\max}^2e^{\frac{2R_{\max}}{(1-\gamma)\lambda_0}}}{\rho^2(1-\gamma)^2}(n_v^{-\frac{2\alpha}{d_s+d_a+2\alpha}}\log^7n_v+n_x^{-\frac{2\alpha}{2d_s+d_a+2\alpha}}\log^{19}n_x), & G=K.
\end{cases}
\end{align*}
The following rates hold under the corresponding sample-size conditions.
\begin{enumerate}
\item\label{item:main-rate-n}
If $n_x=\Omega( n_v^{\frac{2d_s+d_a+2\alpha}{d_s+d_a+2\alpha}})$, then
$$
\mathbb E_{\bD_x,\bD_v,\bA}\Big[\mathcal L_G(\widehat Q_G)-\mathcal L_G(Q_G^*)\Big]\lesssim
\begin{cases}
\displaystyle\frac{R_{\max}^2}{\rho^4(1-\gamma)^2}n_v^{-\frac{2\alpha}{d_s+d_a+2\alpha}}\log^{19}n_v, & G=T,W,\\[3mm]
\displaystyle\frac{(1+\rho)R_{\max}^2}{\rho(1-\gamma)^2}n_v^{-\frac{\alpha}{d_s+d_a+2\alpha}}\log^{\frac{19}{2}}n_v, & G=C,\\[3mm]
\displaystyle\frac{R_{\max}^2e^{\frac{2R_{\max}}{(1-\gamma)\lambda_0}}}{\rho^2(1-\gamma)^2}n_v^{-\frac{2\alpha}{d_s+d_a+2\alpha}}\log^{19}n_v, & G=K.
\end{cases}
$$
\item\label{item:main-rate-total}
For a total offline sample size $\widetilde n$, set $n_v=\omega_v\widetilde n$ and $n_x=\omega_x\widetilde n$ with fixed $\omega_v,\omega_x>0$ and $\omega_v+\omega_x=1$, we have
$$
\mathbb E_{\bD_x,\bD_v,\bA}\Big[\mathcal L_G(\widehat Q_G)-\mathcal L_G(Q_G^*)\Big]\lesssim
\begin{cases}
\displaystyle\frac{R_{\max}^2}{\rho^4(1-\gamma)^2}\widetilde n^{-\frac{2\alpha}{2d_s+d_a+2\alpha}}\log^{19}\widetilde n, & G=T,W,\\[3mm]
\displaystyle\frac{(1+\rho)R_{\max}^2}{\rho(1-\gamma)^2}\widetilde n^{-\frac{\alpha}{2d_s+d_a+2\alpha}}\log^{\frac{19}{2}}\widetilde n, & G=C,\\[3mm]
\displaystyle\frac{R_{\max}^2e^{\frac{2R_{\max}}{(1-\gamma)\lambda_0}}}{\rho^2(1-\gamma)^2}\widetilde n^{-\frac{2\alpha}{2d_s+d_a+2\alpha}}\log^{19}\widetilde n, & G=K.
\end{cases}
$$
\end{enumerate}
\end{theorem}

\begin{remark}
Theorem~\ref{thm:main-loss} separates the errors controlled by the value-sample size $n_v$ and the transition-sample size $n_x$. The term $n_v^{-\frac{2\alpha}{d_s+d_a+2\alpha}}\log^7n_v$ collects the statistical and neural approximation errors of value fitting, together with the generated-sample contribution, while the term involving $n_x$ accounts for conditional transition estimation. The sample-size condition in Theorem~\ref{thm:main-loss}(\ref{item:main-rate-n}) specifies how much transition data are used to obtain the stated rates in terms of $n_v$.

The ambiguity geometry determines how these errors enter the residual bound. TV and $W_2$ ambiguity share the same polynomial rates, whereas the Pearson $\chi^2$ bound has a slower transition-estimation term. For KL ambiguity, the bound has the same polynomial rates as the TV and $W_2$ bounds. Thus, we interpret the rates in Theorem~\ref{thm:main-loss} as bounds for the squared Bellman residual; their consequences for value estimation are addressed next. For fixed continuation functions, a larger $\rho$ permits stronger transition perturbations and makes the worst-case expectation nonincreasing, while, within $0<\rho<1$, the displayed bounds have decreasing coefficients in $\rho$ and the same sample-size exponents.
\end{remark}

\begin{assumption}[Distributional coverage]\label{apt:concentratability}
There exists $\widetilde C<\infty$ such that
$$\sup_{\xi\in\mathfrak M}\xi(E)\leq\widetilde C\int_E g(z)\dd z$$
for every measurable set $E\subseteq\mathcal Z$.
\end{assumption}
This condition bounds the distribution shift from the sampling density $g$ to the target distributions in $\mathfrak M$ \citep{chen2019information,xie2020q,fan2020theoretical}. By Assumption~\ref{apt:concentratability}, we have
$\sup\limits_{\xi\in\mathfrak M}\|f\|_{L^2(\xi)}^2\leq\widetilde C\|f\|_{L^2(g)}^2$
for every measurable $f\in L^2(g)$. Using this comparison, the robust Bellman equation, and Theorem~\ref{thm:main-loss}, we obtain the following value function estimation bound.

\begin{theorem}[Robust value function estimation]\label{thm:main-value}
Suppose that Assumption~\ref{apt:concentratability} and the conditions of Theorem~\ref{thm:main-loss} hold. Then, for each $G\in\{K,T,W,C\}$ and every $\xi\in\mathfrak M$, we have
\begin{align*}
&\mathbb E_{\bD_x,\bD_v,\bA}\Big[\|\widehat Q_G-Q_G^*\|_{L^2(\xi)}^2\Big]\\
&\lesssim
\begin{cases}
\displaystyle\frac{\widetilde C R_{\max}^2}{\rho^4(1-\gamma)^4}(n_v^{-\frac{2\alpha}{d_s+d_a+2\alpha}}\log^7n_v+n_x^{-\frac{2\alpha}{2d_s+d_a+2\alpha}}\log^{19}n_x), & G=T,W,\\[3mm]
\displaystyle\frac{(1+\rho)\widetilde C R_{\max}^2}{\rho(1-\gamma)^4}(n_v^{-\frac{2\alpha}{d_s+d_a+2\alpha}}\log^7n_v+n_x^{-\frac{\alpha}{2d_s+d_a+2\alpha}}\log^{\frac{19}{2}}n_x), & G=C,\\[3mm]
\displaystyle\frac{\widetilde C R_{\max}^2e^{\frac{2R_{\max}}{(1-\gamma)\lambda_0}}}{\rho^2(1-\gamma)^4}(n_v^{-\frac{2\alpha}{d_s+d_a+2\alpha}}\log^7n_v+n_x^{-\frac{2\alpha}{2d_s+d_a+2\alpha}}\log^{19}n_x), & G=K.
\end{cases}
\end{align*}
The following rates hold under the corresponding sample-size conditions.
\begin{enumerate}
\item\label{item:value-rate-n}
Under the conditions of Theorem~\ref{thm:main-loss}(\ref{item:main-rate-n}), we have
$$
\mathbb E_{\bD_x,\bD_v,\bA}\Big[\|\widehat Q_G-Q_G^*\|_{L^2(\xi)}^2\Big]\lesssim
\begin{cases}
\displaystyle\frac{\widetilde C R_{\max}^2}{\rho^4(1-\gamma)^4}n_v^{-\frac{2\alpha}{d_s+d_a+2\alpha}}\log^{19}n_v, & G=T,W,\\[3mm]
\displaystyle\frac{(1+\rho)\widetilde C R_{\max}^2}{\rho(1-\gamma)^4}n_v^{-\frac{\alpha}{d_s+d_a+2\alpha}}\log^{\frac{19}{2}}n_v, & G=C,\\[3mm]
\displaystyle\frac{\widetilde C R_{\max}^2e^{\frac{2R_{\max}}{(1-\gamma)\lambda_0}}}{\rho^2(1-\gamma)^4}n_v^{-\frac{2\alpha}{d_s+d_a+2\alpha}}\log^{19}n_v, & G=K.
\end{cases}
$$
\item\label{item:value-rate-total}
Under the conditions of Theorem~\ref{thm:main-loss}(\ref{item:main-rate-total}), we have
$$
\mathbb E_{\bD_x,\bD_v,\bA}\Big[\|\widehat Q_G-Q_G^*\|_{L^2(\xi)}^2\Big]\lesssim
\begin{cases}
\displaystyle\frac{\widetilde C R_{\max}^2}{\rho^4(1-\gamma)^4}\widetilde n^{-\frac{2\alpha}{2d_s+d_a+2\alpha}}\log^{19}\widetilde n, & G=T,W,\\[3mm]
\displaystyle\frac{(1+\rho)\widetilde C R_{\max}^2}{\rho(1-\gamma)^4}\widetilde n^{-\frac{\alpha}{2d_s+d_a+2\alpha}}\log^{\frac{19}{2}}\widetilde n, & G=C,\\[3mm]
\displaystyle\frac{\widetilde C R_{\max}^2e^{\frac{2R_{\max}}{(1-\gamma)\lambda_0}}}{\rho^2(1-\gamma)^4}\widetilde n^{-\frac{2\alpha}{2d_s+d_a+2\alpha}}\log^{19}\widetilde n, & G=K.
\end{cases}
$$
\end{enumerate}
\end{theorem}

\begin{remark}
Theorem~\ref{thm:main-value} relates the value function estimation error $\E\|\widehat Q_G-Q_G^*\|_{L^2(\xi)}^2$ to the expected Bellman residual risk. Using Assumption~\ref{apt:concentratability} and Bellman contraction, the value estimation bound in Theorem~\ref{thm:main-value} has the same convergence rates as the residual risk bound in Theorem~\ref{thm:main-loss}. 
\end{remark}

We next establish an information-theoretic lower bound for estimating $Q_G^*$ under the squared $L^2(g)$ loss, using the same total offline sample size $n_x+n_v$. The bound applies to all estimators $\widehat Q_G$ based on $\bD_x$ and $\bD_v$.

\begin{theorem}[Information-theoretic lower bound]\label{thm:main-lower}
Consider the observation scheme in Assumption~\ref{ass:coverage} with $g\equiv1,\widetilde n=n_x+n_v$ and $0<\rho<\frac{1}{4}$. Let $\mathfrak E_{\alpha,T}$ denote the class of MDPs satisfying Assumption~\ref{ass:direct-cdm}(i)--(iii) and $Q_{T,M}^*\in\mathcal H^\alpha(\mathcal Z,\Sigma_Q)$. Then,
\begin{equation}\label{eq:lower-risk}
\inf_{\widehat Q_T}\sup_{M\in\mathfrak E_{\alpha,T}}\E_M\|\widehat Q_T-Q_{T,M}^*\|_{L^2(g)}^2\gtrsim\widetilde n^{-\frac{2\alpha}{d_s+d_a+2\alpha}}.
\end{equation}
For joint estimation, with $\widehat{\mathbf Q}=(\widehat Q_K,\widehat Q_T,\widehat Q_W,\widehat Q_C)$, we also have
$$\inf_{\widehat{\mathbf Q}}\sup_{M\in\mathfrak E_{\alpha,T}}\E_M\max_{G\in\{K,T,W,C\}}\|\widehat Q_G-Q_{G,M}^*\|_{L^2(g)}^2\gtrsim\widetilde n^{-\frac{2\alpha}{d_s+d_a+2\alpha}}.$$
Both infima allow all measurable estimators based on the two complete transition batches, together with auxiliary randomization and data-dependent simulation.
\end{theorem}

\begin{remark}
Theorem~\ref{thm:main-lower} describes an estimation limit under the density and target-value regularity conditions defining $\mathfrak E_{\alpha,T}$. The construction uses a common known affine reward and varies only the transition density. Both complete offline batches count toward $\widetilde n$; generating additional samples from fitted models does not increase the information supplied by the observed transitions. The same testing argument establishes a lower bound of order $\widetilde n^{-\frac{\alpha}{d+2\alpha}}$ for the expected $L^2(g)$ estimation error.

The lower-bound class omits the high-order conditioning derivative requirement in Assumption~\ref{ass:direct-cdm}(iv), which remains part of the conditional diffusion upper-bound analysis. The lower bound therefore applies to a larger density class. The four-component maximum-loss bound follows from the TV component on $\mathfrak E_{\alpha,T}$.
\end{remark}

\section{Proof Sketches}\label{sec:sketches}
We outline the proofs of the three theorems in Section~\ref{sec:theory}. Section~\ref{sub:loss-sketch} analyzes the Bellman residual risk. Section~\ref{sub:value-estimation-sketch} relates this risk to the value estimation error and derives the resulting convergence rates. Section~\ref{sub:lower-sketch} presents the information-theoretic lower-bound argument.

\subsection{Proof sketch of Theorem \ref{thm:main-loss}}\label{sub:loss-sketch}
In this section, we sketch the proof of Theorem~\ref{thm:main-loss}, starting with the following decomposition of the Bellman residual risk.

\begin{lemma}[Error decomposition]\label{lem:decomp}
Suppose that Assumptions~\ref{ass:coverage} and \ref{ass:direct-cdm} hold. Then, for each $G\in\{K,T,W,C\}$, we have
\begin{align*}
\E[\mathcal L_G(\widehat Q_G)-\mathcal L_G(Q_G^*)]\lesssim{}& \E\|\mathcal T_{G,P}\widehat Q_G-\widehat{\mathcal T}_G\widehat Q_G\|_{L^2(g)}^2
+\E\|\widehat{\mathcal T}_GQ_G^*-\mathcal T_{G,P}Q_G^*\|_{L^2(g)}^2\\
&+\varepsilon_s+(1+\gamma)^2\varepsilon_a^2,
\end{align*}
where $\varepsilon_s=\E\sup\limits_{Q\in\mathcal Q}\{\overline{\mathcal L}_G(Q)-2\widehat{\mathcal L}_G(Q)\}$ and $\varepsilon_a=\inf\limits_{Q\in\mathcal Q}\|Q-Q_G^*\|_\infty$.
\end{lemma}
The proof is given in Appendix~\ref{sub:decomp-proof}. The terms $\E\|\mathcal T_{G,P}\widehat Q_G-\widehat{\mathcal T}_G\widehat Q_G\|_{L^2(g)}^2$ and $\E\|\widehat{\mathcal T}_GQ_G^*-\mathcal T_{G,P}Q_G^*\|_{L^2(g)}^2$ measure the distribution learning errors at $\widehat Q_G$ and $Q_G^*$, respectively. The term $\varepsilon_s$ accounts for the statistical error from the finite value batch $\bD_v$, while $\varepsilon_a^2$ measures the squared uniform approximation error of $\mathcal Q$ for $Q_G^*$.

\paragraph{Distribution learning error.}
Using Lemma~\ref{lem:cdm-p-error} and the robust functional estimates in Appendix~\ref{sub:operator-error-proof}, we obtain bounds for the transition estimation error. We control the Monte Carlo error uniformly over $\mathcal Q$ to handle the data dependence of $\widehat Q_G$. Combining these estimates with the corresponding bounds at $Q_G^*$, we obtain the following error bounds.

\begin{lemma}[Robust Bellman operator learning]\label{lem:operator-error}
Suppose that Assumption~\ref{ass:direct-cdm} holds and the parameters are chosen as in Remark~\ref{rem:cdm-parameters}. Let $\cQ$ be a ReLU DNN class with size $\mathcal C=\cO(n_v^{\frac{d_s+d_a}{d_s+d_a+2\alpha}}\log^5n_v)$, depth $\cD=\cO(\log n_v)$, width $\cW=\cO(n_v^{\frac{d_s+d_a}{d_s+d_a+2\alpha}}\log^3n_v)$, and weight bound $\cB=\cO(n_v^{\frac{d_s+d_a}{d_s+d_a+2\alpha}})$. Then, we have
\begin{align*}
&\begin{array}{@{}l@{}}
\displaystyle\E\|\mathcal T_{G,P}\widehat Q_G-\widehat{\mathcal T}_G\widehat Q_G\|_{L^2(g)}^2,\\[2mm]
\displaystyle\E\|\widehat{\mathcal T}_GQ_G^*-\mathcal T_{G,P}Q_G^*\|_{L^2(g)}^2
\end{array}\\
&\lesssim
\begin{cases}
\displaystyle\frac{R_{\max}^2}{\rho^4(1-\gamma)^2}(n_v^{-\frac{2\alpha}{d_s+d_a+2\alpha}}\log^7n_v+n_x^{-\frac{2\alpha}{2d_s+d_a+2\alpha}}\log^{19}n_x), & G=T,W,\\[3mm]
\displaystyle\frac{(1+\rho)R_{\max}^2}{\rho(1-\gamma)^2}(n_v^{-\frac{2\alpha}{d_s+d_a+2\alpha}}\log^7n_v+n_x^{-\frac{\alpha}{2d_s+d_a+2\alpha}}\log^{\frac{19}{2}}n_x), & G=C,\\[3mm]
\displaystyle\frac{R_{\max}^2e^{\frac{2R_{\max}}{(1-\gamma)\lambda_0}}}{\rho^2(1-\gamma)^2}(n_v^{-\frac{2\alpha}{d_s+d_a+2\alpha}}\log^7n_v+n_x^{-\frac{2\alpha}{2d_s+d_a+2\alpha}}\log^{19}n_x), & G=K.
\end{cases}
\end{align*}
\end{lemma}

\paragraph{Statistical error.}\label{sub:value-main}
We bound the statistical term in Lemma~\ref{lem:stat-main} using the covering number estimate in Lemma~\ref{lem:NBound}.
%%%
We define $\ell_Q(z)=[Q(z)-\widehat{\mathcal T}_GQ(z)]^2$ and set $C_\ell=(B+\gamma\rho\lambda_0\1\{G=K\})^2\le4B^2$. Using \eqref{eq:estimated-operator} and Lemma~\ref{lem:nonexpansive}, we have
$$0\le\ell_Q\le C_\ell,~~\|\ell_Q-\ell_{Q'}\|_\infty\le2\sqrt{C_\ell}(1+\gamma)\|Q-Q'\|_\infty.$$
Let $\tau_1,\ldots,\tau_{n_v}$ be independent signs with $\Pr(\tau_i=1)=\Pr(\tau_i=-1)=1/2$, independent of the data and model training auxiliaries. For $\eta>0$, define
$$R_{n_v}^{\rm off}(\mathcal Q,\eta| \bD_v,\widehat P)=\E_\tau\sup_{Q\in\mathcal Q}\left\{\frac1{n_v}\sum_i\tau_i\ell_Q(Z_i^v)-\frac\eta{n_v}\sum_i\ell_Q(Z_i^v)^2\right\},$$
with $R_{n_v}^{\rm off}(\mathcal Q,\eta)$ denoting its full expectation. Using the ghost sample comparison, we obtain
\begin{equation}\label{eq:offset-reduction}
 \varepsilon_s\le
        3R_{n_v}^{\rm off}(\mathcal Q,1/(3C_\ell)).
\end{equation}
Using a uniform covering and the Rademacher exponential bound, we obtain, for $\eta,\delta>0$,
\begin{equation}\label{eq:offset-entropy}
 R_{n_v}^{\rm off}(\mathcal Q,\eta)
 \le\frac{1+\log \cN(\mathcal Q,\delta,\|\cdot\|_\infty)}{2\eta n_v} +2\sqrt{C_\ell}(1+\gamma)(1+2\eta C_\ell)\delta .
\end{equation}
Choosing $\eta=\frac{1}{3C_\ell}$ and $\delta=\frac{\sqrt{C_\ell}}{n_v^2}$ in \eqref{eq:offset-reduction}--\eqref{eq:offset-entropy}, we obtain the following lemma.

\begin{lemma}[Statistical error]\label{lem:stat-main}
Suppose $\mathcal Q$ has size $\mathcal C=\cO(n_v^{\frac{d_s+d_a}{d_s+d_a+2\alpha}}\log^5n_v)$, depth $\cD=\cO(\log n_v)$, width $\cW=\cO(n_v^{\frac{d_s+d_a}{d_s+d_a+2\alpha}}\log^3n_v)$, and weight bound $\cB=\cO(n_v^{\frac{d_s+d_a}{d_s+d_a+2\alpha}})$. Then, we have
$$\varepsilon_s\lesssim\frac{R_{\max}^2}{(1-\gamma)^2}n_v^{-\frac{2\alpha}{d_s+d_a+2\alpha}}\log^7n_v.$$
\end{lemma}

\paragraph{Approximation error.}
By Assumption~\ref{ass:Q-smoothness} and the ReLU approximation theory of \citet{jiao2025}, we obtain a bound for $\varepsilon_a^2=\inf\limits_{Q\in\mathcal Q}\|Q-Q_G^*\|_\infty^2$. By $Q_G^*=\mathcal T_{G,P}Q_G^*$ and the $\gamma$-contraction of $\mathcal T_{G,P}$, we have $\|Q-\mathcal T_{G,P}Q\|_\infty\leq(1+\gamma)\|Q-Q_G^*\|_\infty$. Thus, we obtain a bound on the residual of an approximating network directly from its distance to $Q_G^*$. The approximation step in Lemma~\ref{lem:decomp} therefore requires approximating only this fixed target, without imposing uniform approximation of $\mathcal T_{G,P}\mathcal Q$ by $\mathcal Q$ as required by Bellman completeness.

Substituting this approximation bound and the bounds in Lemmas~\ref{lem:operator-error} and \ref{lem:stat-main} into the decomposition in Lemma~\ref{lem:decomp}, we obtain the Bellman residual risk bound stated in Theorem~\ref{thm:main-loss}.

\subsection{Proof sketch for Theorem~\ref{thm:main-value}}\label{sub:value-estimation-sketch}
In this section, we relate the Bellman residual risk under the sampling density $g$ to the value estimation error under a target distribution $\xi\in\mathfrak M$. Using $Q_G^*=\mathcal T_{G,P}Q_G^*$, the triangle inequality, and Assumption~\ref{apt:concentratability}, we bound the value error by the residual and the propagated value error. By the closure of $\mathfrak M$ under admissible transition kernels and policies, and after taking the supremum over $\mathfrak M$ and rearranging, we obtain, for each realization of $\widehat Q_G$ and every $\xi\in\mathfrak M$,
$$\|\widehat Q_G-Q_G^*\|_{L^2(\xi)}^2\leq\frac{\widetilde C}{(1-\gamma)^2}\|\widehat Q_G-\mathcal T_{G,P}\widehat Q_G\|_{L^2(g)}^2.$$
Taking expectations and using $\mathcal L_G(Q_G^*)=0$, we obtain
$$\E\|\widehat Q_G-Q_G^*\|_{L^2(\xi)}^2\leq\frac{\widetilde C}{(1-\gamma)^2}\E[\mathcal L_G(\widehat Q_G)-\mathcal L_G(Q_G^*)].$$
Substituting the residual risk bounds from Theorem~\ref{thm:main-loss} into this inequality, we obtain the value estimation bounds and convergence rates in Theorem~\ref{thm:main-value}.

\subsection{Proof sketch for Theorem~\ref{thm:main-lower}}\label{sub:lower-sketch}
Under the uniform design $g\equiv1$, we construct a family of MDPs in $\mathfrak E_{\alpha,T}$ with a common known affine reward and transition densities $p_\theta(y\mid z)=1+u_\theta(z)\phi(y)$. The localized perturbations have amplitude $\tau^\alpha$ and preserve the required H\"older bounds. For a suitable binary packing $\Theta_\tau$, the corresponding TV robust optimal action-value functions satisfy, for distinct $\theta,\theta'\in\Theta_\tau$,
$$\log|\Theta_\tau|\gtrsim\tau^{-(d_s+d_a)},~~\|Q_\theta-Q_{\theta'}\|_{L^2(g)}^2\gtrsim\tau^{2\alpha}.$$
Let $\mathbb Q_\theta$ denote the law of the observed transitions and auxiliary randomization, and let $\mathbb Q_0$ correspond to the unperturbed model. Using independence of the transitions and the common conditional law of the auxiliary randomization, we obtain
$$\KL(\mathbb Q_\theta\Vert\mathbb Q_0)\lesssim\widetilde n\tau^{2\alpha},~~\widetilde n=n_x+n_v.$$
Choosing $\tau=c_\tau\widetilde n^{-\frac{1}{d_s+d_a+2\alpha}}$ with a sufficiently small fixed $c_\tau>0$, we bound these KL divergences by $\frac{1}{16}\log|\Theta_\tau|$. By Fano's inequality, we obtain
$$\inf_{\widehat Q_T}\sup_{M\in\mathfrak E_{\alpha,T}}\E_M\|\widehat Q_T-Q_{T,M}^*\|_{L^2(g)}^2\gtrsim\widetilde n^{-\frac{2\alpha}{d_s+d_a+2\alpha}}.$$
The joint bound follows because the maximum of the four estimation losses is at least the TV loss. The full proof is given in Appendix~\ref{sec:main-lower}.

\section{Conclusion}\label{sec:conclusion}

We combine conditional diffusion modeling with Bellman residual least squares to study robust optimal action-value estimation on continuous state and action spaces. The same fitted transition model is used for all four ambiguity sets, and the corresponding empirical robust Bellman operators are used to formulate value estimation as a residual minimization problem over a class of bounded ReLU networks.
By separately controlling the operator estimation error and the value learning error, we establish finite-sample bounds for the Bellman residual risk. 
%%%
Under the corresponding conditions, the expected residual risk is bounded by $\widetilde O(n_v^{-\frac{2\alpha}{d_s+d_a+2\alpha}})$ for KL, TV, and $W_2$ ambiguity, and by $\widetilde O(n_v^{-\frac{\alpha}{d_s+d_a+2\alpha}})$ for $\chi^2$ ambiguity. Under a concentrability condition, we obtain expected squared $L^2$ value estimation error bounds of the same orders. These results characterize how transition data, value data, and the ambiguity sets affect estimation accuracy. The analysis does not require Bellman completeness.
For the total number of observed transitions $\widetilde n=n_x+n_v$, we obtain expected squared $L^2$ value estimation error bounds of order $\widetilde O(\widetilde n^{-\frac{2\alpha}{2d_s+d_a+2\alpha}})$ for KL, TV, and $W_2$ ambiguity, and $\widetilde O(\widetilde n^{-\frac{\alpha}{2d_s+d_a+2\alpha}})$ for $\chi^2$ ambiguity. For the same total number of observed transitions, we also establish an information-theoretic lower bound of order $\widetilde n^{-\frac{2\alpha}{d_s+d_a+2\alpha}}$. Future work could further investigate lower bounds for different ambiguity sets and evaluate the proposed method numerically.

\appendix
\section*{Appendix}

In this appendix, Appendix~\ref{app:upper} provides the proof of Theorem~\ref{thm:main-loss}, including the dual representations, contraction properties, and error bounds for operator and value learning. Appendix~\ref{sec:main-value} proves Theorem~\ref{thm:main-value}. Appendix~\ref{sec:main-lower} establishes the information-theoretic lower bound in Theorem~\ref{thm:main-lower}. Appendix~\ref{app:auxiliary} collects auxiliary results on ReLU approximation, covering numbers, and conditional diffusion estimation.

\section{Proof of Theorem \ref{thm:main-loss}}\label{app:upper}
We prove Theorem~\ref{thm:main-loss} by combining Lemmas~\ref{lem:decomp}, \ref{lem:operator-error}, and \ref{lem:stat-main} with the ReLU approximation result in Lemma~\ref{lem:relu-holder-approximation}.

\subsection{Proofs of Dual Representations and Contraction}
\label{app:implementation}

\begin{lemma}%[Dual representations]
\label{lem:duals}
For a Borel probability law $\mu$ on $\Sspace$ and
$v\in C(\Sspace;[0,B])$, we have
\begin{align}
 \mathcal R_{K,\mu}v&=\sup_{0\le\lambda\le B/\rho}\{-\lambda\log(\mu e^{-v/\lambda})-\rho\lambda\},\label{eq:dual-K}\\
 \mathcal R_{T,\mu}v&=\sup_{0\le t\le B}\{\mu\min(v,t)-\rho(t-\min_{\Sspace}v)\},\label{eq:dual-T}\\
 \mathcal R_{W,\mu}v&=\sup_{0\le\lambda\le B/\rho^2}\{\mu h_{v,\lambda}-\rho^2\lambda\},~~ h_{v,\lambda}(y)=\min_{x\in\Sspace}\{v(x)+\lambda\|x-y\|_2^2\},\label{eq:dual-W}\\
 \mathcal R_{C,\mu}v&=\sup_{0\le t\le T_\rho}\{t-\sqrt{(1+\rho)\mu[t-v]_+^2}\},~~ T_\rho=B(1+\rho^{-1/2}).\label{eq:dual-C}
\end{align}
For $\lambda=0$, the objective in \eqref{eq:dual-K} is defined by
\[
\begin{aligned}
 F_\mu(0)&:=\lim_{\lambda\downarrow0}\{-\lambda\log(\mu e^{-v/\lambda})-\rho\lambda\}\\
 &=\essinf_\mu v=\sup\{c\in\mathbb R:\mu(\{y\in\Sspace:v(y)<c\})=0\}.
\end{aligned}
\]
\end{lemma}
\begin{proof}
If $B=0$, every value and displayed supremum is zero. Assume $B>0$.
%%%
Fix $\nu\in\mathcal U_K(\mu)$, so $\nu\ll\mu$ and $\KL(\nu\Vert\mu)\le\rho$. For $\lambda>0$, set $Z_\lambda=\mu e^{-v/\lambda}$, $f_\lambda=Z_\lambda^{-1}e^{-v/\lambda}$, and $\mu_\lambda=f_\lambda\mu$. Using $0\le v\le B$, we obtain
$$0<e^{-B/\lambda}\le Z_\lambda\le1,~~f_\lambda>0,~~\mu f_\lambda=1.$$
Since $\mu_\lambda$ is equivalent to $\mu$, we have $\nu\ll\mu_\lambda$. Expanding the density ratio and using feasibility of $\nu$, we obtain
\begin{align*}
\nu v+\lambda\KL(\nu\Vert\mu)&=\lambda\KL(\nu\Vert\mu_\lambda)-\lambda\log Z_\lambda,\\
\nu v&\ge-\lambda\log Z_\lambda-\lambda\KL(\nu\Vert\mu)\\
&\ge-\lambda\log Z_\lambda-\rho\lambda=:F(\lambda).
\end{align*}
Taking the infimum over feasible $\nu$ and the supremum over $\lambda>0$, we obtain
\begin{equation}
\mathcal R_{K,\mu}v\ge\sup_{\lambda>0}F(\lambda).
\end{equation}
Write $m_\mu=\essinf_\mu v$ and $q_\epsilon=\mu\{v<m_\mu+\epsilon\}>0$. For every $\epsilon>0$, we have
\begin{align*}
q_\epsilon e^{-(m_\mu+\epsilon)/\lambda}&\le Z_\lambda\le e^{-m_\mu/\lambda},\\
m_\mu&\le-\lambda\log Z_\lambda\le m_\mu+\epsilon-\lambda\log q_\epsilon.
\end{align*}
Letting $\lambda\downarrow0$ and then $\epsilon\downarrow0$, we obtain $F(\lambda)\to m_\mu=:F(0)$. Also, we have
$$F(\lambda)\le B-\rho\lambda<0\le F(0),~~\lambda>B/\rho.$$
By continuity on $[0,B/\rho]$ and the tail bound, we obtain a global maximizer $\lambda_*\in[0,B/\rho]$ on $[0,\infty)$. If $\lambda_*>0$, it is an interior point of this full domain, including when $\lambda_*=B/\rho$. By locally dominated differentiation and the first-order condition, we obtain
$$0=F'(\lambda_*)=\KL(\mu_{\lambda_*}\Vert\mu)-\rho,~~\mu_{\lambda_*}v=-\lambda_*\log Z_{\lambda_*}-\rho\lambda_*=F(\lambda_*).$$
The law $\mu_{\lambda_*}$ is feasible and attains the weak-duality bound.
%%%
If $\lambda_*=0$, put $q=\mu\{v=m_\mu\}$ and $L_\lambda=\mu e^{-(v-m_\mu)/\lambda}$. By dominated convergence, we have
$$L_\lambda\longrightarrow q,~~F(\lambda)-F(0)=-\lambda(\log L_\lambda+\rho).$$
If $q<e^{-\rho}$, the last expression is positive for all sufficiently small $\lambda>0$, contradicting maximality. Hence, we have
\begin{gather*}
q\ge e^{-\rho}>0,~~f_0=\frac{\1\{v=m_\mu\}}q\ge0,\\
\mu f_0=1,~~\mu(f_0\log f_0)=\log(1/q)\le\rho,\\
\mu(f_0v)=m_\mu.
\end{gather*}
The law $f_0\mu$ attains $F(0)$, proving \eqref{eq:dual-K} in both cases.
%%%
Set $m_0=\min_{y\in\Sspace}v(y)$ and $w(y)=v(y)-m_0$. Fix a probability law $\nu$ satisfying $\TV(\nu,\mu)\le\rho$. Let $\eta=\nu-\mu$ be the signed measure on $\Sspace$, with Jordan decomposition
$$\eta=\sigma^+-\sigma^-,~~\sigma^+=\eta^+,~~\sigma^-=\eta^-.$$
Here $\sigma^+$ and $\sigma^-$ are mutually singular finite nonnegative measures representing the added and removed probability mass. For every Borel set $E\subseteq\Sspace$, we have
$$\sigma^-(E)=\sup_{\substack{A\subseteq E\\A\text{ Borel}}}\{\mu(A)-\nu(A)\}\le\mu(E).$$
By $\sigma^-\ll\mu$ and the Radon--Nikodym theorem, we obtain a Borel measurable function $h=h_\nu:\Sspace\to[0,1]$, defined up to a $\mu$-null set, such that
$$h=\frac{\dd\sigma^-}{\dd\mu},~~\sigma^-(E)=\int_Eh(y)\mu(\dd y)=:(h\mu)(E).$$
Write
$$\mu h=\int_{\Sspace}h(y)\mu(\dd y),~~\sigma^+v=\int_{\Sspace}v(y)\sigma^+(\dd y).$$
Using $\eta(\Sspace)=0$ and the stated TV convention, we obtain
$$\sigma^+(\Sspace)=\sigma^-(\Sspace)=\mu h=\TV(\nu,\mu)\le\rho.$$
Define the admissible removal functions by
$$\mathcal H_\rho=\{h:\Sspace\to[0,1]\text{ Borel measurable}:\mu h\le\rho\}.$$
Using $v\ge m_0$ and $\nu=\mu-h\mu+\sigma^+$, we obtain
\begin{align*}
\nu v&=\mu v-\mu(hv)+\sigma^+v\\
&\ge\mu v-\mu(hv)+m_0\mu h=\mu v-\mu(hw)\\
&\ge\mu v-\sup_{h\in\mathcal H_\rho}\mu(hw).
\end{align*}
Taking the infimum over feasible $\nu$, we obtain the same lower bound for $\mathcal R_{T,\mu}v$.
%%%
Conversely, fix any $h\in\mathcal H_\rho$ and choose $x_0\in\arg\min\limits_{\Sspace}v$. Define the probability law
$$\nu_h(E)=\int_E[1-h(y)]\mu(\dd y)+(\mu h)\1_E(x_0),~~E\subseteq\Sspace\text{ Borel}.$$
Equivalently, $\nu_h=(1-h)\mu+(\mu h)\delta_{x_0}$. Using $0\le h\le1$ and $v(x_0)=m_0$, we obtain, for every Borel set $E$,
\begin{gather*}
\nu_h\ge0,~~\nu_h(\Sspace)=1-\mu h+\mu h=1,\\
0\le\int_Eh\dd\mu\le\mu h,~~0\le(\mu h)\1_E(x_0)\le\mu h,\\
\TV(\nu_h,\mu)=\sup_E\left|(\mu h)\1_E(x_0)-\int_Eh\dd\mu\right|\le\mu h\le\rho,\\
\nu_hv=\mu v-\mu(hv)+m_0\mu h=\mu v-\mu(hw).
\end{gather*}
Since each $\nu_h$ is feasible, we have
$$\mathcal R_{T,\mu}v\le\inf_{h\in\mathcal H_\rho}\nu_hv=\mu v-\sup_{h\in\mathcal H_\rho}\mu(hw).$$
Combining the two inequalities, we obtain
\begin{equation}
\mathcal R_{T,\mu}v=\mu v-\sup_{h\in\mathcal H_\rho}\mu(hw).
\end{equation}
For $h\in\mathcal H_\rho$ and $c\ge0$, using $hw\le ch+[w-c]_+$, we obtain
$$\mu(hw)\le\rho c+\mu[w-c]_+.$$
If $\mu\{w>0\}\le\rho$, choose $c_*=0$ and $h_*=\1\{w>0\}$. Then we have
\begin{gather*}
0\le h_*\le1,~~\mu h_*=\mu\{w>0\}\le\rho,\\
h_*\in\mathcal H_\rho,~~\mu(h_*w)=\mu w=\rho c_*+\mu[w-c_*]_+.
\end{gather*}
Otherwise, choose the upper-tail threshold
$$c_*=\inf\{c\ge0:\mu\{w>c\}\le\rho\}>0.$$
By continuity of measures from above and below at the threshold, we have $\mu\{w>c_*\}\le\rho\le\mu\{w\ge c_*\}$. Set
$$h_*=\1\{w>c_*\}+a_*\1\{w=c_*\},~~a_*=\begin{cases}\frac{\rho-\mu\{w>c_*\}}{\mu\{w=c_*\}},&\mu\{w=c_*\}>0,\\0,&\mu\{w=c_*\}=0.\end{cases}$$
In this second case, the tail inequalities ensure $0\le a_*\le1$; when $\mu\{w=c_*\}=0$, they also ensure $\mu\{w>c_*\}=\rho$. Using the definition of $h_*$, we obtain
$$0\le h_*\le1,~~\mu h_*=\rho,~~\mu(h_*w)=\rho c_*+\mu[w-c_*]_+.$$
In both cases, $h_*\in\mathcal H_\rho$ attains the bound at $c_*\ge0$. Hence, we obtain
$$\sup_{h\in\mathcal H_\rho}\mu(hw)=\inf_{c\ge0}\{\rho c+\mu[w-c]_+\}.$$
Substituting $t=c+m_0$ and using $v-[v-t]_+=\min(v,t)$, we obtain
$$\mathcal R_{T,\mu}v=\sup_{t\ge m_0}\{\mu\min(v,t)-\rho(t-m_0)\}.$$
For $t<m_0$, the objective equals $(1-\rho)t+\rho m_0$ and is increasing. For $t>B$, it equals $\mu v-\rho(t-m_0)$ and is decreasing. Restricting the supremum to $[0,B]$, we obtain \eqref{eq:dual-T}.
%%%
Let $\Gamma_\mu$ be the probability laws on $\Sspace\times\Sspace$ with second marginal $\mu$, and define
\begin{gather*}
c(\pi)=\int\|x-y\|^2\dd\pi,~~a(\pi)=\int v(x)\dd\pi,\\
\phi(t)=\min_{\pi\in\Gamma_\mu, c(\pi)\le t}a(\pi),~~t\ge0.
\end{gather*}
The set $\Gamma_\mu$ is weakly compact, both functionals are continuous, and the diagonal coupling is feasible. By mixing couplings, we obtain
$$0\le\phi(t)\le B,~~\phi(\theta t+(1-\theta)t')\le\theta\phi(t)+(1-\theta)\phi(t'),~~0\le\theta\le1.$$
The function $\phi$ is finite, convex, and nonincreasing on $[0,\infty)$.  By convexity and $\rho^2>0$, we obtain a supporting slope $-\lambda_*\in\partial\phi(\rho^2)$ with $\lambda_*\ge0$. For every $\pi\in\Gamma_\mu$, we have
$$a(\pi)\ge\phi(c(\pi))\ge\phi(\rho^2)-\lambda_*[c(\pi)-\rho^2].$$
Choose $\pi_\rho\in\Gamma_\mu$ with $c(\pi_\rho)\le\rho^2$ and $a(\pi_\rho)=\phi(\rho^2)$. Combining this supporting inequality with feasibility of $\pi_\rho$, we obtain
\begin{align*}
\inf_{\pi\in\Gamma_\mu}\{a(\pi)+\lambda_*[c(\pi)-\rho^2]\}&\ge\phi(\rho^2),\\
\inf_{\pi\in\Gamma_\mu}\{a(\pi)+\lambda[c(\pi)-\rho^2]\}&\le a(\pi_\rho)+\lambda[c(\pi_\rho)-\rho^2]\le\phi(\rho^2),~~\lambda\ge0.
\end{align*}
Since the compact-space transport minimum is attained, we have
\begin{equation}\label{eq:transport-lagrange}
\mathcal R_{W,\mu}v=\phi(\rho^2)=\sup_{\lambda\ge0}\left\{\inf_{\pi\in\Gamma_\mu}[a(\pi)+\lambda c(\pi)]-\lambda\rho^2\right\}.
\end{equation}
For fixed $\lambda\ge0$ and $x,y\in\Sspace$, put $g_\lambda(x,y)=v(x)+\lambda\|x-y\|^2$ and $h_\lambda(y)=\min_{x\in\Sspace}g_\lambda(x,y)$. For $\delta>0$, choose a finite $\delta$-net $\{x_j\}\subseteq\Sspace$ in the maximum norm and define
$$j_\delta(y)=\min\arg\min_jg_\lambda(x_j,y),~~x_\delta(y)=x_{j_\delta(y)}.$$
The finite comparison defines a Borel map. By continuity of $v$ on $\Sspace$, we have $\omega_v(\delta)=\sup\limits_{\|x-x'\|_\infty\le\delta}|v(x)-v(x')|\to0$. Using the coupling of $x_\delta(Y)$ and $Y\sim\mu$, and then letting $\delta\downarrow0$, we obtain
\begin{align*}
\mu h_\lambda&\le\inf_{\pi\in\Gamma_\mu}\int g_\lambda\dd\pi\le\int g_\lambda(x_\delta(y),y)\mu(\dd y)\\
&\le\mu h_\lambda+\omega_v(\delta)+2\lambda d_s\delta,\\
\inf_{\pi\in\Gamma_\mu}[a(\pi)+\lambda c(\pi)]&=\mu h_\lambda.
\end{align*}
Using $0\le h_\lambda(y)\le v(y)\le B$, we have
$$\mu h_\lambda-\lambda\rho^2\le B-\lambda\rho^2<0\le\mu h_0,~~\lambda>B/\rho^2.$$
Substituting these identities into \eqref{eq:transport-lagrange}, we obtain \eqref{eq:dual-W}; see also \citet{gao2023}.
%%%
For $\nu\in\mathcal U_C(\mu)$, let $f=\dd\nu/\dd\mu$. This density has a Borel measurable representative. Since $\nu$ is a probability law and $\chi^2(\nu\Vert\mu)\le\rho$, we have
$$f\ge0~~\mu\text{-almost everywhere},~~\mu f=1,~~\mu(f-1)^2=\mu f^2-1\le\rho.$$
Conversely, every Borel measurable $f\ge0$ with $\mu f=1$ and $\mu f^2\le1+\rho$ defines a feasible probability law $\nu=f\mu$. Thus, we obtain
$$\mathcal R_{C,\mu}v=\inf_{\substack{f\in L^2(\mu), f\ge0~~\mu\text{-a.e.}\\\mu f=1, \mu f^2\le1+\rho}}\mu(fv).$$
For every feasible $f$ and $t\in\mathbb R$, by Cauchy--Schwarz, we obtain
\begin{equation}\label{eq:pearson-weak}
\mu(fv)=t-\mu\{f(t-v)\}\ge t-\mu\{f[t-v]_+\}\ge t-\sqrt{(1+\rho)\mu[t-v]_+^2}=:J(t).
\end{equation}
For $t<0$, we have $J(t)=t\le J(0)=0$. For $t>B$, put $m_1=\mu v$ and $\sigma^2=\Var_\mu(v)\le m_1(B-m_1)\le B^2/4$. Differentiating $J$, we obtain
$$J'(t)=1-\frac{\sqrt{1+\rho}(t-m_1)}{\sqrt{(t-m_1)^2+\sigma^2}}<0,~~t\ge T_\rho.$$
By continuity and the tail bounds, we obtain a global maximizer $t_*\in[0,T_\rho)$. Set $A_*=\mu[t_*-v]_+^2$. If $A_*>0$, then $t_*>0$. By dominated differentiation and the first-order condition at this interior maximizer, we have
$$\frac{\sqrt{1+\rho} \mu[t_*-v]_+}{\sqrt{A_*}}=1.$$
Setting $f_*=\sqrt{1+\rho}[t_*-v]_+/\sqrt{A_*}$, we obtain
\begin{gather*}
f_*\ge0,~~\mu f_*=1,\\
\mu f_*^2=1+\rho,~~\mu(f_*v)=t_*-\sqrt{(1+\rho)A_*}=J(t_*).
\end{gather*}
If $A_*=0$, set $m_\mu=\essinf_\mu v$. By maximality of $t_*$, we have
$$t_*\le m_\mu,~~J(t_*)=t_*,~~J(m_\mu)=m_\mu~~\Longrightarrow~~t_*=m_\mu.$$
Write $q=\mu\{v=m_\mu\}$ and suppose $q<(1+\rho)^{-1}$. By continuity from above, we obtain a $b$ satisfying
$$0<b<T_\rho-m_\mu,~~\mu\{v<m_\mu+b\}<(1+\rho)^{-1}.$$
Since $v\ge m_\mu$ almost surely, we have
$$\mu[m_\mu+b-v]_+^2\le b^2\mu\{v<m_\mu+b\},~~J(m_\mu+b)\ge m_\mu+b-b\sqrt{(1+\rho)\mu\{v<m_\mu+b\}}>m_\mu,$$
contradicting maximality. Hence, we have
\begin{gather*}
q\ge(1+\rho)^{-1},~~f_0=\frac{\1\{v=m_\mu\}}q\ge0,\\
\mu f_0=1,~~\mu f_0^2=1/q\le1+\rho,\\
\mu(f_0v)=m_\mu.
\end{gather*}
In both cases, a feasible density attains $J(t_*)$. Combining this equality with \eqref{eq:pearson-weak}, we obtain \eqref{eq:dual-C}, with the Pearson normalization of \citet[Lemma~1]{duchi2021uniform}.
\end{proof}

The primal definitions also control changes in the continuation function.
\begin{lemma}%[$\gamma$-contraction]
\label{lem:nonexpansive}
Let $G\in\{K,T,W,C\}$. For $v,w\in C(\Sspace;[0,B])$ and
$Q,Q'\in C(\mathcal Z;[0,B])$,
\begin{equation}\label{eq:nonexpansive}
\begin{aligned}
\|\mathcal T_{G,\mu}Q-\mathcal T_{G,\mu}Q'\|_\infty\le\gamma\|Q-Q'\|_\infty,\\
\|\widehat{\mathcal T}_GQ-\widehat{\mathcal T}_GQ'\|_\infty\le\gamma\|Q-Q'\|_\infty.
\end{aligned}
\end{equation}
\end{lemma}

\begin{proof}
Put $\delta=\|v-w\|_\infty$.  Since $\mu\in\mathcal U_G(\mu)$, we have a nonempty feasible set. For every $\nu\in\mathcal U_G(\mu)$, we have
$$\nu w-\delta\le\nu v\le\nu w+\delta.$$
Taking infima over the same nonempty feasible set, we obtain
$$\mathcal R_{G,\mu}w-\delta\le\mathcal R_{G,\mu}v\le\mathcal R_{G,\mu}w+\delta.$$
For $V_Q(y)=\max_aQ(y,a)$, we also have
$$|V_Q(y)-V_{Q'}(y)|\le\max_a|Q(y,a)-Q'(y,a)|\le\|Q-Q'\|_\infty.$$
Combining these inequalities, we obtain, for every $z\in\mathcal Z$,
\begin{align*}
|\mathcal T_{G,\mu}Q(z)-\mathcal T_{G,\mu}Q'(z)|&=\gamma|\mathcal R_{G,\mu_z}V_Q-\mathcal R_{G,\mu_z}V_{Q'}|\\
&\le\gamma\|V_Q-V_{Q'}\|_\infty\le\gamma\|Q-Q'\|_\infty.
\end{align*}
Taking the supremum over $z$, we obtain the bound for $\mathcal T_{G,\mu}$ in \eqref{eq:nonexpansive}.
For $G\in\{T,W,C\}$, the same argument applies to the empirical nominal laws in \eqref{eq:estimated-operator}. For $G=K$, set $\delta=\|Q-Q'\|_\infty$ and $A_Q(\lambda,z)=n^{-1}\sum_{j=1}^n e^{-V_Q(\widehat Y_j)/\lambda}$. Since $|V_Q-V_{Q'}|\le\delta$, we have
$$e^{-\delta/\lambda}\le\frac{A_Q(\lambda,z)}{A_{Q'}(\lambda,z)}\le e^{\delta/\lambda},~~\lambda\in[\lambda_0,B/\rho].$$
Taking logarithms and suprema over the same interval in \eqref{eq:estimated-operator}, we obtain
$$|\widehat{\mathcal T}_KQ(z)-\widehat{\mathcal T}_KQ'(z)|\le\gamma\delta.$$
Taking the supremum over $z$, we obtain the bound for $\widehat{\mathcal T}_G$ in \eqref{eq:nonexpansive}.
\end{proof}

\subsection{Proof of Lemma~\ref{lem:decomp}}\label{sub:decomp-proof}
\begin{proof}
Fix the fitted model.  In this proof, $\E_{\bD_v}$ averages over the independent value batch $\bD_v$; the loss depends only on its state--action inputs $Z_1^v,\ldots,Z_{n_v}^v$. By $\mathcal T_{G,P}Q_G^*=Q_G^*$, we have
\begin{align*}
\mathcal L_G(\widehat Q_G)-\mathcal L_G(Q_G^*)&=\|\mathcal T_{G,P}\widehat Q_G-\widehat{\mathcal T}_G\widehat Q_G+\widehat{\mathcal T}_G\widehat Q_G-\widehat Q_G\|_{L^2(g)}^2\\
&\le2\|\mathcal T_{G,P}\widehat Q_G-\widehat{\mathcal T}_G\widehat Q_G\|_{L^2(g)}^2+2\overline{\mathcal L}_G(\widehat Q_G).
\end{align*}
Using empirical optimality, we obtain
\begin{align*}
2\overline{\mathcal L}_G(\widehat Q_G)&=2\{\overline{\mathcal L}_G(\widehat Q_G)-2\widehat{\mathcal L}_G(\widehat Q_G)\}+4\widehat{\mathcal L}_G(\widehat Q_G)\\
&\le2\sup_{Q\in\mathcal Q}\{\overline{\mathcal L}_G(Q)-2\widehat{\mathcal L}_G(Q)\}+4\inf_{Q\in\mathcal Q}\widehat{\mathcal L}_G(Q).
\end{align*}
For every $Q$ fixed with respect to $ \bD_v$, by the sampling scheme, we have
$$\E_{ \bD_v}\widehat{\mathcal L}_G(Q)=\overline{\mathcal L}_G(Q),~~\E_{ \bD_v}\inf_Q\widehat{\mathcal L}_G(Q)\le\inf_Q\E_{ \bD_v}\widehat{\mathcal L}_G(Q)=\inf_Q\overline{\mathcal L}_G(Q).$$
For every feasible $Q$, by the fixed-point equation, we have
$$\widehat{\mathcal T}_GQ-Q=(\widehat{\mathcal T}_GQ-\widehat{\mathcal T}_GQ_G^*)+(\widehat{\mathcal T}_GQ_G^*-\mathcal T_{G,P}Q_G^*)+(Q_G^*-Q).$$
By Lemma~\ref{lem:nonexpansive}, the triangle inequality, and $\int g=1$, we obtain
\begin{align*}
\overline{\mathcal L}_G(Q)&\le2\|\widehat{\mathcal T}_GQ_G^*-\mathcal T_{G,P}Q_G^*\|_{L^2(g)}^2+2\left(\|\widehat{\mathcal T}_GQ-\widehat{\mathcal T}_GQ_G^*\|_2+\|Q_G^*-Q\|_2\right)^2\\
&\le2\|\widehat{\mathcal T}_GQ_G^*-\mathcal T_{G,P}Q_G^*\|_{L^2(g)}^2+2(1+\gamma)^2\|Q-Q_G^*\|_\infty^2.
\end{align*}
Combining these bounds after taking $\E_{ \bD_v}$, we obtain
\begin{align*}
\E_{ \bD_v}[\mathcal L_G(\widehat Q_G)-\mathcal L_G(Q_G^*)]&\le2\E_{ \bD_v}\|\mathcal T_{G,P}\widehat Q_G-\widehat{\mathcal T}_G\widehat Q_G\|_{L^2(g)}^2+8\|\widehat{\mathcal T}_GQ_G^*-\mathcal T_{G,P}Q_G^*\|_{L^2(g)}^2\\
&\phantom{\le{}}+2\E_{ \bD_v}\sup_{Q\in\mathcal Q}\{\overline{\mathcal L}_G(Q)-2\widehat{\mathcal L}_G(Q)\}+8(1+\gamma)^2\varepsilon_a^2.
\end{align*}
Taking $\E_{\bD_x,\bA}$, we obtain the proof.
\end{proof}

\subsection{Proof of Lemma \ref{lem:operator-error}}\label{sub:operator-error-proof}
\begin{proof}
Let $z=(s,a)$ and $V_Q(y)=\max\limits_{a'\in\Aspace}Q(y,a')$. Conditionally on the fitted law $\widehat P_z$, let $\widehat Y_1,\ldots,\widehat Y_n$ be independent generated next states. The empirical operators are defined by the sample averages in \eqref{eq:estimated-operator}. In the pointwise bounds below, we suppress the argument $z$. Adding and subtracting $\mathcal T_{G,\widehat P}Q$, we obtain
\begin{equation}
\begin{aligned}
|\mathcal T_{G,P}Q-\widehat{\mathcal T}_GQ|^2&=\left|(\mathcal T_{G,P}Q-\mathcal T_{G,\widehat P}Q)+(\mathcal T_{G,\widehat P}Q-\widehat{\mathcal T}_GQ)\right|^2\\
&\lesssim\underbrace{|\mathcal T_{G,P}Q-\mathcal T_{G,\widehat P}Q|^2+|\mathcal T_{G,\widehat P}Q-\widehat{\mathcal T}_GQ|^2}_{\mathscr Q}.
\end{aligned}
\end{equation}
For the fitted and target value functions, write
\begin{gather*}
\bE\widehat{\mathscr Q}:=\bE\left[|\mathcal T_{G,P}\widehat Q-\mathcal T_{G,\widehat P}\widehat Q|^2+|\mathcal T_{G,\widehat P}\widehat Q-\widehat{\mathcal T}_G\widehat Q|^2\right],\\
\bE\mathscr Q^*:=\bE\left[|\mathcal T_{G,P}Q^*-\mathcal T_{G,\widehat P}Q^*|^2+|\mathcal T_{G,\widehat P}Q^*-\widehat{\mathcal T}_GQ^*|^2\right].
\end{gather*}
\paragraph{Error bounds for $Q=\widehat Q_G$.}
Since $\widehat Q\in\cQ$, we have
\begin{align*}
\bE_{\bD_x}\left[|\mathcal T_{G,\widehat P}\widehat Q-\widehat{\mathcal T}_{G}\widehat Q|^2\right]\leq\bE_{\bD_x}\left[\sup_{Q\in\cQ}|\mathcal T_{G,\widehat P}Q-\widehat{\mathcal T}_{G}Q|^2\right].
\end{align*}
By Lemma~\ref{lem:nonexpansive} and \eqref{eq:estimated-operator}, we have
\[
\begin{aligned}
|\mathcal T_{G,\widehat P}Q_1-\mathcal T_{G,\widehat P}Q_2|&\leq\gamma\|Q_1-Q_2\|_\infty,\\
|\widehat{\mathcal T}_GQ_1-\widehat{\mathcal T}_GQ_2|&\leq\gamma\|Q_1-Q_2\|_\infty.
\end{aligned}
\]
Let $\cQ_\varepsilon\subseteq\cQ$ be a finite $\varepsilon$-cover of $\cQ$ under $\|\cdot\|_\infty$. For every $Q\in\cQ$, choose $Q_\varepsilon\in\cQ_\varepsilon$ such that $\|Q-Q_\varepsilon\|_\infty\leq\varepsilon$. By the preceding inequality, we obtain
\[
|\mathcal T_{G,\widehat P}Q-\mathcal T_{G,\widehat P}Q_\varepsilon|\leq\varepsilon,~~ |\widehat{\mathcal T}_{G}Q-\widehat{\mathcal T}_{G}Q_\varepsilon|\leq\varepsilon.
\]
By the triangle inequality, we have
\[
|\mathcal T_{G,\widehat P}Q-\widehat{\mathcal T}_{G}Q|\leq|\mathcal T_{G,\widehat P}Q_\varepsilon-\widehat{\mathcal T}_{G}Q_\varepsilon|+2\varepsilon.
\]
By squaring both sides and taking the supremum over $Q\in\cQ$, we obtain
\begin{equation}
\sup_{Q\in\cQ}|\mathcal T_{G,\widehat P}Q-\widehat{\mathcal T}_{G}Q|^2\lesssim\max_{Q_\varepsilon\in\cQ_\varepsilon}|\mathcal T_{G,\widehat P}Q_\varepsilon-\widehat{\mathcal T}_{G}Q_\varepsilon|^2+\varepsilon^2.
\end{equation}
Taking expectations and combining the preceding bounds, we obtain
\begin{equation}\label{eq:robust-mc-cover}
\bE_{\bD_x}\left[|\mathcal T_{G,\widehat P}\widehat Q-\widehat{\mathcal T}_{G}\widehat Q|^2\right]\lesssim\varepsilon^2+\bE_{\bD_x}\left[\max_{Q\in\cQ_\varepsilon}|\mathcal T_{G,\widehat P}Q-\widehat{\mathcal T}_{G}Q|^2\right].
\end{equation}
With the size, depth, width, and weight bound of the ReLU DNN class $\cQ$ as
\[
\mathcal C=\cO(n_v^{\frac{d_s+d_a}{d_s+d_a+2\alpha}}\log^5 n_v),~~ \cD=\cO(\log n_v),~~ \cW=\cO(n_v^{\frac{d_s+d_a}{d_s+d_a+2\alpha}}\log^3 n_v),~~ \cB=\cO(n_v^{\frac{d_s+d_a}{d_s+d_a+2\alpha}}).
\]
By Lemma~\ref{lem:NBound}, we have
\begin{equation}\label{eq:mc-network-entropy}
\log\left(2(n+1)\cN\left(\cQ,\frac{1}{n},\|\cdot\|_\infty\right)\right)\lesssim n_v^{\frac{d_s+d_a}{d_s+d_a+2\alpha}}\log^6n_v(\log n+\log n_v).
\end{equation}
We now consider the three cases separately.

\begin{itemize}
\item For $G\in\{T,W\}$.
Define $h_{T,Q,t}(y)=\min\{V_Q(y),t\}$ for $t\in I_T=\left[0,\frac{R_{\max}}{1-\gamma}\right]$, and $h_{W,Q,\lambda}(y)=\inf\limits_{x\in\mathcal S}\{V_Q(x)+\lambda\|x-y\|^2\}$ for $\lambda\in I_W=\left[0,\frac{R_{\max}}{\rho^2(1-\gamma)}\right]$. Using the dual representations, we obtain, for any nominal distributions $\eta,\nu$,
\[
|\mathcal R_{G,\eta}V_Q-\mathcal R_{G,\nu}V_Q|\leq\sup_{\theta\in I_G}|(\eta-\nu)h_{G,Q,\theta}|.
\]
Since $0\leq h_{G,Q,\theta}\leq\frac{R_{\max}}{1-\gamma}$, the distribution error satisfies
\[
|\mathcal T_{G,P}\widehat Q-\mathcal T_{G,\widehat P}\widehat Q|^2\leq\frac{R_{\max}^2}{(1-\gamma)^2}\TV^2(P,\widehat P).
\]
Using \eqref{eq:estimated-operator}, we obtain
\[
|\mathcal T_{G,\widehat P}Q-\widehat{\mathcal T}_GQ|\leq\sup_{\theta\in I_G}\left|\widehat P h_{G,Q,\theta}-\frac1n\sum_{j=1}^n h_{G,Q,\theta}(\widehat Y_j)\right|.
\]
For the parameter discretization, we have
\[
\|h_{T,Q,t}-h_{T,Q,t'}\|_\infty\leq|t-t'|,~~ \|h_{W,Q,\lambda}-h_{W,Q,\lambda'}\|_\infty\leq\operatorname{diam}(\mathcal S)^2|\lambda-\lambda'|.
\]
Take $\Theta_{T,n}=\left\{\frac{kR_{\max}}{n(1-\gamma)}:0\leq k\leq n\right\}$ and $\Theta_{W,n}=\left\{\frac{kR_{\max}}{\rho^2n(1-\gamma)}:0\leq k\leq n\right\}$. Then, we have
\begin{align*}
&\sup_{\theta\in I_G}\left|\widehat P h_{G,Q,\theta}-\frac1n\sum_{j=1}^n h_{G,Q,\theta}(\widehat Y_j)\right|\\
&~~\leq\max_{\theta\in\Theta_{G,n}}\left|\widehat P h_{G,Q,\theta}-\frac1n\sum_{j=1}^n h_{G,Q,\theta}(\widehat Y_j)\right|+\frac{2R_{\max}}{n(1-\gamma)}\begin{cases}1,&G=T,\\ \frac{\operatorname{diam}(\mathcal S)^2}{\rho^2},&G=W,\end{cases}\\
&~~\lesssim\max_{\theta\in\Theta_{G,n}}\left|\widehat P h_{G,Q,\theta}-\frac1n\sum_{j=1}^n h_{G,Q,\theta}(\widehat Y_j)\right|+\frac{R_{\max}}{n(1-\gamma)\rho^2}.
\end{align*}
By Hoeffding's inequality and a union bound, we have
\[
\begin{aligned}
&\mathbb P\bigg(\max_{\substack{Q\in\cQ_\varepsilon\\\theta\in\Theta_{G,n}}}\left|\widehat P h_{G,Q,\theta}-\frac1n\sum_{j=1}^n h_{G,Q,\theta}(\widehat Y_j)\right|^2>u\bigg)\\
&~~\leq2(n+1)\cN(\cQ,\varepsilon,\|\cdot\|_\infty)\exp\Big(-\frac{2n(1-\gamma)^2u}{R_{\max}^2}\Big)\Big.
\end{aligned}
\]
Integrating this tail bound, squaring the discretization estimate, and applying \eqref{eq:robust-mc-cover}, we obtain
\[
\bE_{\bD_x} \left[|\mathcal T_{G,\widehat P}\widehat Q-\widehat{\mathcal T}_{G}\widehat Q|^2\right]\lesssim\varepsilon^2+\frac{R_{\max}^2}{(1-\gamma)^2}\Big(\frac{\log\left(2(n+1)\cN(\cQ,\varepsilon,\|\cdot\|_\infty)\right)}{n}+\frac{1}{n^2\rho^4}\Big).
\]
Setting $\varepsilon=\frac{1}{n}$ and using \eqref{eq:mc-network-entropy}, we obtain
\begin{equation}
\bE_{\bD_x} \left[|\mathcal T_{G,\widehat P}\widehat Q-\widehat{\mathcal T}_{G}\widehat Q|^2\right]\lesssim \frac{R_{\max}^2}{(1-\gamma)^2\rho^4}\frac{{n_v}^{\frac{d_s+d_a}{d_s+d_a+2\alpha}}\log^6{n_v}(\log n+\log {n_v})}{n}.
\end{equation}
\item For $G=C$.
Define $g_{Q,t}(y)=[t-V_Q(y)]_+$ for $0\leq t\leq\frac{R_{\max}}{1-\gamma}\left(1+\frac{1}{\sqrt\rho}\right)$. Using the dual representation and $(\sqrt a-\sqrt b)^2\leq|a-b|$, we obtain
\begin{align*}
|\mathcal T_{C,P}\widehat Q-\mathcal T_{C,\widehat P}\widehat Q|^2&\leq(1+\rho)\sup_{0\leq t\leq\frac{R_{\max}}{1-\gamma}\left(1+\frac{1}{\sqrt\rho}\right)}|(P-\widehat P)[t-V_{\widehat Q}]_+^2|\\
&\leq\frac{(1+\rho)R_{\max}^2}{(1-\gamma)^2}\left(1+\frac{1}{\sqrt\rho}\right)^2\TV(P,\widehat P)\\
&\lesssim \frac{(1+\rho)R_{\max}^2}{\rho(1-\gamma)^2}\TV(P,\widehat P)
\end{align*}

Using \eqref{eq:estimated-operator}, we obtain
\[
|\mathcal T_{C,\widehat P}Q-\widehat{\mathcal T}_{C}Q|\leq\sqrt{1+\rho}\sup_{0\leq t\leq\frac{R_{\max}}{1-\gamma}\left(1+\frac{1}{\sqrt\rho}\right)}\left|\sqrt{\widehat P g_{Q,t}^2}-\sqrt{\frac1n\sum_{j=1}^n g_{Q,t}^2(\widehat Y_j)}\right|.
\]
For fixed $Q,t$, write
$$a=\widehat P g_{Q,t}^2,~~b=\frac1n\sum_{j=1}^n g_{Q,t}^2(\widehat Y_j).$$
By Bernstein's inequality and $\operatorname{Var}_{\widehat P}(g_{Q,t}^2)\leq\frac{R_{\max}^2}{(1-\gamma)^2}\left(1+\frac{1}{\sqrt\rho}\right)^2a$, we have, with probability at least $1-2e^{-s}$,
\[
|b-a|\leq\frac{R_{\max}}{1-\gamma}\left(1+\frac{1}{\sqrt\rho}\right)\sqrt{\frac{2as}{n}}+\frac{2R_{\max}^2}{3(1-\gamma)^2}\left(1+\frac{1}{\sqrt\rho}\right)^2\frac{s}{n}.
\]
If $a\geq\frac{R_{\max}^2}{(1-\gamma)^2}\left(1+\frac{1}{\sqrt\rho}\right)^2\frac{s}{n}$, using $\sqrt a+\sqrt b\geq\sqrt a$, we obtain
$$|\sqrt b-\sqrt a|\lesssim\frac{R_{\max}}{1-\gamma}\left(1+\frac{1}{\sqrt\rho}\right)\sqrt{\frac{s}{n}}.$$
Otherwise, by the same Bernstein bound, we have
$$b\lesssim\frac{R_{\max}^2}{(1-\gamma)^2}\left(1+\frac{1}{\sqrt\rho}\right)^2\frac{s}{n},$$
and obtain the same bound for $|\sqrt b-\sqrt a|$. Thus, for a universal constant $c>0$, we have
\[
\mathbb P_{\bD_x} \left(\left|\sqrt{\widehat P g_{Q,t}^2}-\sqrt{\frac1n\sum_{j=1}^n g_{Q,t}^2(\widehat Y_j)}\right|^2>u\right)\leq2\exp\left(-\frac{cn(1-\gamma)^2u}{R_{\max}^2\left(1+\frac{1}{\sqrt\rho}\right)^2}\right).
\]
For any probability measure $\eta$, by the reverse triangle inequality, we have
\[
\left|\sqrt{\eta g_{Q,t}^2}-\sqrt{\eta g_{Q,t'}^2}\right|\leq\|g_{Q,t}-g_{Q,t'}\|_{L^2(\eta)}\leq|t-t'|.
\]
Consequently, the grid $\Theta_{C,n}=\left\{\frac{kR_{\max}}{n(1-\gamma)}\left(1+\frac{1}{\sqrt\rho}\right):0\leq k\leq n\right\}$ approximates the supremum over $t$ with error at most $\frac{2R_{\max}}{n(1-\gamma)}\left(1+\frac{1}{\sqrt\rho}\right)$. Taking a union bound over $\cQ_\varepsilon\times\Theta_{C,n}$, integrating the tail bound capped at $1$, and applying \eqref{eq:robust-mc-cover} with $\varepsilon=\frac{1}{n}$, we obtain
\begin{equation}
\bE_{\bD_x} \left[|\mathcal T_{C,\widehat P}\widehat Q-\widehat{\mathcal T}_{C}\widehat Q|^2\right]\lesssim \frac{(1+\rho)R_{\max}^2}{\rho(1-\gamma)^2}\frac{{n_v}^{\frac{d_s+d_a}{d_s+d_a+2\alpha}}\log^6{n_v}(\log n+\log {n_v})}{n}.
\end{equation}

\item For $G=K$.
Write $F_{\eta,\widehat Q}(\lambda)=-\lambda\log(\eta e^{-\frac{V_{\widehat Q}}{\lambda}})-\rho\lambda$. By the additional KL regularity condition, we have
$$\mathcal R_{K,\eta}V_{\widehat Q}=\sup_{\lambda_0\leq\lambda\leq\frac{R_{\max}}{\rho(1-\gamma)}}F_{\eta,\widehat Q}(\lambda),~~\eta\in\{P,\widehat P\}.$$
Here $P=P_z$ and $\widehat P=\widehat P_z$, with the input $z$ suppressed. Since $\eta e^{-\frac{V_{\widehat Q}}{\lambda}}\geq e^{-\frac{R_{\max}}{(1-\gamma)\lambda_0}}$ for $\lambda\geq\lambda_0$, by the mean value theorem, we obtain
$$|\mathcal R_{K,P}V_{\widehat Q}-\mathcal R_{K,\widehat P}V_{\widehat Q}|\leq\frac{R_{\max}}{\rho(1-\gamma)}e^{\frac{R_{\max}}{(1-\gamma)\lambda_0}}\sup_{\lambda_0\leq\lambda\leq\frac{R_{\max}}{\rho(1-\gamma)}}|(P-\widehat P)e^{-\frac{V_{\widehat Q}}{\lambda}}|.$$
Using $0\leq e^{-\frac{V_{\widehat Q}}{\lambda}}\leq1$, we obtain
\begin{equation}
|\mathcal T_{K,P}\widehat Q-\mathcal T_{K,\widehat P}\widehat Q|^2\lesssim\frac{R_{\max}^2e^{\frac{2R_{\max}}{(1-\gamma)\lambda_0}}}{\rho^2(1-\gamma)^2}\TV^2(P,\widehat P).
\end{equation}
Using \eqref{eq:estimated-operator} and the mean value theorem, we obtain
$$|\mathcal T_{K,\widehat P}\widehat Q-\widehat{\mathcal T}_K\widehat Q|\leq\frac{R_{\max}}{\rho(1-\gamma)}e^{\frac{R_{\max}}{(1-\gamma)\lambda_0}}\sup_{\lambda_0\leq\lambda\leq\frac{R_{\max}}{\rho(1-\gamma)}}\left|\widehat P e^{-\frac{V_{\widehat Q}}{\lambda}}-\frac{1}{n}\sum_{j=1}^n e^{-\frac{V_{\widehat Q}(\widehat Y_j)}{\lambda}}\right|.$$
For $Q,Q'\in\mathcal Q$ and $\lambda,\lambda'\geq\lambda_0$, we have
$$
\left\|e^{-\frac{V_Q}{\lambda}}-e^{-\frac{V_Q}{\lambda'}}\right\|_\infty\leq\frac{R_{\max}}{(1-\gamma)\lambda_0^2}|\lambda-\lambda'|,~
\left\|e^{-\frac{V_Q}{\lambda}}-e^{-\frac{V_{Q'}}{\lambda}}\right\|_\infty\leq\frac{1}{\lambda_0}\|Q-Q'\|_\infty.
$$
Choose a grid $\Theta_{\lambda_0,n}$ on $[\lambda_0,\frac{R_{\max}}{\rho(1-\gamma)}]$ with mesh at most $\frac{(1-\gamma)\lambda_0^2}{R_{\max}n}$ and cardinality at most $2+\frac{R_{\max}^2n}{\rho(1-\gamma)^2\lambda_0^2}$. Let $\cQ_\varepsilon\subseteq\mathcal Q$ be a uniform $\varepsilon$-net. By the preceding inequalities, we obtain
$$
\sup_{\substack{Q\in\mathcal Q\\\lambda_0\leq\lambda\leq\frac{R_{\max}}{\rho(1-\gamma)}}}\left|\widehat P e^{-\frac{V_Q}{\lambda}}-\frac{1}{n}\sum_{j=1}^n e^{-\frac{V_Q(\widehat Y_j)}{\lambda}}\right|\leq\max_{\substack{Q\in\cQ_\varepsilon\\\lambda\in\Theta_{\lambda_0,n}}}\left|\widehat P e^{-\frac{V_Q}{\lambda}}-\frac{1}{n}\sum_{j=1}^n e^{-\frac{V_Q(\widehat Y_j)}{\lambda}}\right|+\frac{2}{n}+\frac{2\varepsilon}{\lambda_0}.
$$
Conditioning on the frozen model $\widehat P$, by Hoeffding's inequality and a union bound, we have, for $u>0$,
$$\mathbb{P}_{\bD_x} \Big(\max_{\substack{Q\in\cQ_\varepsilon\\\lambda\in\Theta_{\lambda_0,n}}}\big|\widehat P e^{-\frac{V_Q}{\lambda}}-\frac{1}{n}\sum_{j=1}^n e^{-\frac{V_Q(\widehat Y_j)}{\lambda}}\big|^2>u \Big)\leq\min\left\{1,2|\Theta_{\lambda_0,n}|\cN(\mathcal Q,\varepsilon,\|\cdot\|_\infty)e^{-2nu}\right\}.$$
Integrating this tail bound, using the covering-number estimate for $\mathcal Q$, and setting $\varepsilon=\frac{1}{n}$, we obtain, for sufficiently large $n$ and $n_v$,
\begin{equation}
\bE\left[|\mathcal T_{K,\widehat P}\widehat Q-\widehat{\mathcal T}_K\widehat Q|^2\right]\lesssim\frac{R_{\max}^2e^{\frac{2R_{\max}}{(1-\gamma)\lambda_0}}}{\rho^2(1-\gamma)^2n} n_v^{\frac{d_s+d_a}{d_s+d_a+2\alpha}}\log^6n_v(\log n+\log n_v).
\end{equation}
\end{itemize}
By Lemma~\ref{lem:cdm-p-error} and Cauchy--Schwarz, we have
\[
\bE \Big[\TV^2(P,\widehat P)\Big]\lesssim n_x^{-\frac{2\alpha}{2d_s+d_a+2\alpha}}\log^{19}n_x,~\bE \Big[\TV(P,\widehat P)\Big]\lesssim n_x^{-\frac{\alpha}{2d_s+d_a+2\alpha}}\log^{\frac{19}{2}}n_x.
\]
Combining these estimates with the preceding distribution and Monte Carlo error bounds, we obtain, for $0<\rho\leq1$,
$$
\bE\widehat{\mathscr{Q}}\lesssim
\begin{cases}
\displaystyle\frac{R_{\max}^2}{(1-\gamma)^2}\Big(\frac{n_v^{\frac{d_s+d_a}{d_s+d_a+2\alpha}}\log^6n_v(\log n+\log n_v)}{n\rho^4}+n_x^{-\frac{2\alpha}{2d_s+d_a+2\alpha}}\log^{19}n_x\Big), & G=T,W,\\[3mm]
\displaystyle\frac{(1+\rho)R_{\max}^2}{\rho(1-\gamma)^2}\Big(\frac{n_v^{\frac{d_s+d_a}{d_s+d_a+2\alpha}}\log^6n_v(\log n+\log n_v)}{n}+n_x^{-\frac{\alpha}{2d_s+d_a+2\alpha}}\log^{\frac{19}{2}}n_x\Big), & G=C,\\[3mm]
\displaystyle\frac{R_{\max}^2e^{\frac{2R_{\max}}{(1-\gamma)\lambda_0}}}{\rho^2(1-\gamma)^2}\Big(\frac{n_v^{\frac{d_s+d_a}{d_s+d_a+2\alpha}}\log^6n_v(\log n+\log n_v)}{n}+n_x^{-\frac{2\alpha}{2d_s+d_a+2\alpha}}\log^{19}n_x\Big), & G=K.
\end{cases}
$$
Suppose further that $n=\Omega(n_v)$. For sufficiently large $n_v$, we have
$$\frac{n_v^{\frac{d_s+d_a}{d_s+d_a+2\alpha}}\log^6n_v(\log n+\log n_v)}{n}\lesssim n_v^{-\frac{2\alpha}{d_s+d_a+2\alpha}}\log^7n_v.$$
Combining the preceding bounds and using $0<\rho\leq1$, we obtain
$$
\bE\widehat{\mathscr{Q}}\lesssim
\begin{cases}
\displaystyle\frac{R_{\max}^2}{\rho^4(1-\gamma)^2}\Big(n_v^{-\frac{2\alpha}{d_s+d_a+2\alpha}}\log^7n_v+n_x^{-\frac{2\alpha}{2d_s+d_a+2\alpha}}\log^{19}n_x\Big), & G=T,W,\\[3mm]
\displaystyle\frac{(1+\rho)R_{\max}^2}{\rho(1-\gamma)^2}\Big(n_v^{-\frac{2\alpha}{d_s+d_a+2\alpha}}\log^7n_v+n_x^{-\frac{\alpha}{2d_s+d_a+2\alpha}}\log^{\frac{19}{2}}n_x\Big), & G=C,\\[3mm]
\displaystyle\frac{R_{\max}^2e^{\frac{2R_{\max}}{(1-\gamma)\lambda_0}}}{\rho^2(1-\gamma)^2}\Big(n_v^{-\frac{2\alpha}{d_s+d_a+2\alpha}}\log^7n_v+n_x^{-\frac{2\alpha}{2d_s+d_a+2\alpha}}\log^{19}n_x\Big), & G=K.
\end{cases}
$$
Using the preceding arguments with the singleton class $\{Q_G^*\}$ and Lemma~\ref{lem:cdm-p-error}, we obtain, for fixed $0<\rho\leq1$ and $\lambda_0>0$ and sufficiently large sample sizes,
$$
\bE\mathscr{Q}^*\lesssim
\begin{cases}
\displaystyle\frac{R_{\max}^2}{(1-\gamma)^2}\Big(\frac{\log(2n)}{n\rho^4}+n_x^{-\frac{2\alpha}{2d_s+d_a+2\alpha}}\log^{19}n_x\Big), & G=T,W,\\[3mm]
\displaystyle\frac{(1+\rho)R_{\max}^2}{\rho(1-\gamma)^2}\Big(\frac{\log(2n)}{n}+n_x^{-\frac{\alpha}{2d_s+d_a+2\alpha}}\log^{\frac{19}{2}}n_x\Big), & G=C,\\[3mm]
\displaystyle\frac{R_{\max}^2e^{\frac{2R_{\max}}{(1-\gamma)\lambda_0}}}{\rho^2(1-\gamma)^2}\Big(\frac{\log(2n)}{n}+n_x^{-\frac{2\alpha}{2d_s+d_a+2\alpha}}\log^{19}n_x\Big), & G=K.
\end{cases}
$$
For $n=\Omega(n_v)$ and sufficiently large $n_v$, we have
$$\frac{\log(2n)}{n}\lesssim\frac{\log n_v}{n_v}\lesssim n_v^{-\frac{2\alpha}{d_s+d_a+2\alpha}}\log^7n_v.$$
Combining the preceding bounds and using $0<\rho\leq1$, we obtain
$$
\bE\mathscr{Q}^*\lesssim
\begin{cases}
\displaystyle\frac{R_{\max}^2}{\rho^4(1-\gamma)^2}\Big(n_v^{-\frac{2\alpha}{d_s+d_a+2\alpha}}\log^7n_v+n_x^{-\frac{2\alpha}{2d_s+d_a+2\alpha}}\log^{19}n_x\Big), & G=T,W,\\[3mm]
\displaystyle\frac{(1+\rho)R_{\max}^2}{\rho(1-\gamma)^2}\Big(n_v^{-\frac{2\alpha}{d_s+d_a+2\alpha}}\log^7n_v+n_x^{-\frac{\alpha}{2d_s+d_a+2\alpha}}\log^{\frac{19}{2}}n_x\Big), & G=C,\\[3mm]
\displaystyle\frac{R_{\max}^2e^{\frac{2R_{\max}}{(1-\gamma)\lambda_0}}}{\rho^2(1-\gamma)^2}\Big(n_v^{-\frac{2\alpha}{d_s+d_a+2\alpha}}\log^7n_v+n_x^{-\frac{2\alpha}{2d_s+d_a+2\alpha}}\log^{19}n_x\Big), & G=K.
\end{cases}
$$
\end{proof}

\subsection{Proof of Lemma \ref{lem:stat-main}}

\begin{proof}
Fix $G\in\{K,T,W,C\}$ and condition on the fitted model and frozen sampler seed streams. Denote this conditioning information by $\mathscr H$. By their independence of the value inputs, we have $Z_1^v,\ldots,Z_{n_v}^v\overset{\mathrm{i.i.d.}}\sim g(z)\dd z$ conditionally on $\mathscr H$. For a bounded measurable function $f$, write
$$\mathsf Pf=\int_{\mathcal Z}f(z)g(z)\dd z,~~\mathsf P_{n_v}f=\frac1{n_v}\sum_{i=1}^{n_v}f(Z_i^v),~~\ell_Q(z)=[Q(z)-\widehat{\mathcal T}_GQ(z)]^2.$$
The population and empirical fitted-operator losses are $\overline{\mathcal L}_G(Q)=\mathsf P\ell_Q$ and $\widehat{\mathcal L}_G(Q)=\mathsf P_{n_v}\ell_Q$. For $G=K$, by \eqref{eq:estimated-operator} and $0\le V_Q\le B$, we have $-\gamma\rho\lambda_0\le\widehat{\mathcal T}_KQ\le B$. For $G\in\{T,W,C\}$, we have $0\le\widehat{\mathcal T}_GQ\le B$. Set $C_\ell=(B+\gamma\rho\lambda_0\1\{G=K\})^2$. Using these bounds and Lemma~\ref{lem:nonexpansive}, we obtain
\begin{align*}
0\le\ell_Q&\le C_\ell,~~\ell_Q^2\le C_\ell\ell_Q,\\
|\ell_Q(z)-\ell_{Q'}(z)|&=\left|[Q-\widehat{\mathcal T}_GQ](z)-[Q'-\widehat{\mathcal T}_GQ'](z)\right|\left|[Q-\widehat{\mathcal T}_GQ](z)+[Q'-\widehat{\mathcal T}_GQ'](z)\right|\\
&\le2\sqrt{C_\ell}\left(|Q(z)-Q'(z)|+|\widehat{\mathcal T}_GQ(z)-\widehat{\mathcal T}_GQ'(z)|\right)\\
&\le2\sqrt{C_\ell}(1+\gamma)\|Q-Q'\|_\infty,\\
\|\ell_Q^2-\ell_{Q'}^2\|_\infty&\le4{C_\ell}^{3/2}(1+\gamma)\|Q-Q'\|_\infty.
\end{align*}
By Lemma~\ref{lem:NBound} and these continuity bounds, we obtain a countable uniformly dense subset of $\mathcal Q$ over which all suprema may be taken. Let $Z_1',\ldots,Z_{n_v}'$ be an independent copy of the value inputs, conditionally on $\mathscr H$, and write $\mathsf P_{n_v}'f=n_v^{-1}\sum_i f(Z_i')$. Using $\ell_Q^2\le C_\ell\ell_Q$, we have
\begin{align*}
\frac32(\mathsf P-\mathsf P_{n_v})\ell_Q-\frac1{2C_\ell}(\mathsf P+\mathsf P_{n_v})\ell_Q^2-(\mathsf P-2\mathsf P_{n_v})\ell_Q=\frac12(\mathsf P+\mathsf P_{n_v})(\ell_Q-\ell_Q^2/C_\ell)\ge0.
\end{align*}
Let $\tau_1,\ldots,\tau_{n_v}$ be independent Rademacher signs, independent of all other randomness. In the next display, expectations are conditional on $\mathscr H$. By Jensen's inequality, exchangeability of each pair $(Z_i^v,Z_i')$, and subadditivity of the supremum, we obtain
\begin{align*}
\varepsilon_s(\mathscr H)&:=\E_{\bD_v}\sup_{Q\in\mathcal Q}(\mathsf P-2\mathsf P_{n_v})\ell_Q\\
&\le\E_{\bD_v,\bD_v'}\sup_{Q\in\mathcal Q}\left\{\frac32(\mathsf P_{n_v}'-\mathsf P_{n_v})\ell_Q-\frac1{2C_\ell}(\mathsf P_{n_v}'+\mathsf P_{n_v})\ell_Q^2\right\}\\
&=\E_{\bD_v,\bD_v',\tau}\sup_{Q\in\mathcal Q}\left\{\frac3{2n_v}\sum_i\tau_i[\ell_Q(Z_i')-\ell_Q(Z_i^v)]-\frac1{2C_\ell n_v}\sum_i[\ell_Q(Z_i')^2+\ell_Q(Z_i^v)^2]\right\}\\
&\le3\E_{\bD_v}R_{n_v}^{\rm off}(\mathcal Q,1/(3C_\ell)\mid\bD_v,\mathscr H).
\end{align*}
Here $R_{n_v}^{\rm off}(\mathcal Q,\eta\mid\bD_v,\mathscr H)=\E_\tau\sup_{Q\in\mathcal Q}\{n_v^{-1}\sum_i\tau_i\ell_Q(Z_i^v)-\eta\mathsf P_{n_v}\ell_Q^2\}$. The last inequality uses the identical conditional laws of the two batches and the symmetry of the signs. Taking expectations over $\mathscr H$, we obtain \eqref{eq:offset-reduction}.
Fix the value inputs, $\eta>0$, and $\delta>0$. Choose a deterministic feasible $\delta$-net $\mathcal Q_\delta\subset\mathcal Q$ of cardinality $M_\delta$. For every $Q\in\mathcal Q$, choose $Q^\circ\in\mathcal Q_\delta$ with $\|Q-Q^\circ\|_\infty\le\delta$. By the preceding loss bounds, we have
\begin{align*}
\frac1{n_v}\sum_i\tau_i\ell_Q(Z_i^v)-\eta\mathsf P_{n_v}\ell_Q^2&\le\frac1{n_v}\sum_i\tau_i\ell_{Q^\circ}(Z_i^v)-\eta\mathsf P_{n_v}\ell_{Q^\circ}^2+2\sqrt{C_\ell}(1+\gamma)(1+2\eta C_\ell)\delta.
\end{align*}
For $Q^\circ\in\mathcal Q_\delta$, put $a_i=\ell_{Q^\circ}(Z_i^v)$ and $H_{Q^\circ}=n_v^{-1}\sum_i(\tau_i a_i-\eta a_i^2)$. Using independence of the signs and $\cosh(u)\le e^{u^2/2}$, we obtain
\begin{align*}
\E_\tau e^{2\eta n_vH_{Q^\circ}}&=\prod_i e^{-2\eta^2a_i^2}\cosh(2\eta a_i)\le1,\\
\E_\tau\max_{Q^\circ\in\mathcal Q_\delta}H_{Q^\circ}&\le\frac1{2\eta n_v}\E_\tau\log\sum_{Q^\circ\in\mathcal Q_\delta}e^{2\eta n_vH_{Q^\circ}}\\
&\le\frac1{2\eta n_v}\log\sum_{Q^\circ\in\mathcal Q_\delta}\E_\tau e^{2\eta n_vH_{Q^\circ}}\le\frac{\log M_\delta}{2\eta n_v},\\
R_{n_v}^{\rm off}(\mathcal Q,\eta\mid\bD_v,\mathscr H)&\le\frac{\log M_\delta}{2\eta n_v}+2\sqrt{C_\ell}(1+\gamma)(1+2\eta C_\ell)\delta.
\end{align*}
Taking the infimum over feasible $\delta$-nets and then expectations, we obtain \eqref{eq:offset-entropy}. Choosing $\eta=1/(3C_\ell)$ as in \eqref{eq:offset-reduction} and $\delta=\sqrt{C_\ell}/n_v^2$, we obtain
$$\varepsilon_s\le\frac{9C_\ell\log M_\delta}{2n_v}+\frac{10C_\ell (1+\gamma)}{n_v^2}.$$
Write $d=d_s+d_a$. The network size, depth, width, and parameter bound are specified in Lemma~\ref{lem:stat-main} as
$$\begin{aligned}
\mathcal C&=O\left(n_v^{\frac{d}{d+2\alpha}}\log^5n_v\right),~~\mathcal D=O(\log n_v),\\
\mathcal W&=O\left(n_v^{\frac{d}{d+2\alpha}}\log^3n_v\right),~~\mathcal B=O\left(n_v^{\frac{d}{d+2\alpha}}\right).
\end{aligned}$$
Choose the feasible net by selecting a point of $\mathcal Q$ from each ball in a $\delta/2$-cover of the ambient ReLU class that meets $\mathcal Q$. By Lemma~\ref{lem:NBound}, we have
\begin{align*}
\log M_\delta&\lesssim\mathcal C\mathcal D\log\left(2+\frac{2\mathcal B\mathcal W\mathcal D}{\delta}\right)\\
&\lesssim n_v^{\frac{d}{d+2\alpha}}\log^5n_v\cdot\log n_v\cdot\log\left(2+\frac{n_v^{2+\frac{2d}{d+2\alpha}}\log^4n_v}{\sqrt{C_\ell}}\right)\\
&\lesssim n_v^{\frac{d}{d+2\alpha}}\log^7n_v.
\end{align*}
Since $\lambda_0\le B/\rho$, we have $C_\ell\le4B^2$. Substituting this bound and $B=R_{\max}/(1-\gamma)$, we obtain, for sufficiently large $n_v$,
\begin{align*}
\varepsilon_s\lesssim C_\ell\left(n_v^{\frac{d}{d+2\alpha}-1}\log^7n_v+n_v^{-2}\right)
\lesssim\frac{R_{\max}^2}{(1-\gamma)^2}n_v^{-\frac{2\alpha}{d_s+d_a+2\alpha}}\log^7n_v.
\end{align*}
\end{proof}

\begin{proof}[Proof of Theorem~\ref{thm:main-loss}]
By Lemma~\ref{lem:relu-holder-approximation} and Assumption~\ref{ass:Q-smoothness}, we have
$$\varepsilon_a^2=\inf_{Q\in\mathcal Q}\|Q-Q_G^*\|_\infty^2\lesssim n_v^{-\frac{2\alpha}{d_s+d_a+2\alpha}}.$$
Substituting this estimate and the bounds in Lemmas~\ref{lem:operator-error} and \ref{lem:stat-main} into Lemma~\ref{lem:decomp}, we obtain the first bound.
Using $n_x\gtrsim n_v^{\frac{2d_s+d_a+2\alpha}{d_s+d_a+2\alpha}}$ and eventual monotonicity of the transition-estimation rates, we obtain
\begin{align*}
&n_v^{-\frac{2\alpha}{d_s+d_a+2\alpha}}\log^7n_v+n_x^{-\frac{2\alpha}{2d_s+d_a+2\alpha}}\log^{19}n_x\lesssim n_v^{-\frac{2\alpha}{d_s+d_a+2\alpha}}\log^{19}n_v,\\
&n_v^{-\frac{2\alpha}{d_s+d_a+2\alpha}}\log^7n_v+n_x^{-\frac{\alpha}{2d_s+d_a+2\alpha}}\log^{\frac{19}{2}}n_x\lesssim n_v^{-\frac{\alpha}{d_s+d_a+2\alpha}}\log^{\frac{19}{2}}n_v.
\end{align*}
Substituting these estimates into the first bound, we obtain the stated rates in terms of $n_v$.
Substituting $n_v=\omega_v\widetilde n$ and $n_x=\omega_x\widetilde n$ into the first bound, we obtain the stated rates in terms of $\widetilde n$.
\end{proof}

\section{Proof of Theorem~\ref{thm:main-value}}\label{sec:main-value}
\begin{proof}[Proof of Theorem~\ref{thm:main-value}]
Fix a $\widehat Q$ and define $\Delta:=\sup\limits_{\xi\in\mathfrak M}\|\widehat Q-Q^*\|_{L^2(\xi)}$. Boundedness implies $\Delta<\infty$. Since $Q^*=\mathcal T_{G,P}Q^*$, the triangle inequality and Assumption~\ref{apt:concentratability} give, for every $\xi\in\mathfrak M$,
\[
\|\widehat Q-Q^*\|_{L^2(\xi)}\leq\sqrt{\widetilde C}\|\widehat Q-\mathcal T_{G,P}\widehat Q\|_{L^2(g)}+\|\mathcal T_{G,P}\widehat Q-\mathcal T_{G,P}Q^*\|_{L^2(\xi)}.
\]
By the definition of the robust expectation and Jensen's inequality,
\[
|(\mathcal T_{G,P}\widehat Q)(s,a)-(\mathcal T_{G,P}Q^*)(s,a)|^2\leq\gamma^2\sup_{\widetilde P\in\mathcal U_G(P(\cdot| s,a))}\int_{\Sspace}|V_{\widehat Q}(y)-V_{Q^*}(y)|^2 \widetilde P(dy).
\]
Moreover, $|V_{\widehat Q}(y)-V_{Q^*}(y)|^2\leq\sup\limits_{a'\in\cA}|\widehat Q(y,a')-Q^*(y,a')|^2$. For any $\delta>0$, choose a measurable policy $\pi_\delta$ such that
\[
\int_{\cA}|\widehat Q(y,a')-Q^*(y,a')|^2 \pi_\delta(da'| y)\geq\sup_{a'\in\cA}|\widehat Q(y,a')-Q^*(y,a')|^2-\delta.
\]
Choose a measurable transition kernel $\widetilde P_\delta(\cdot| s,a)\in\mathcal U_G(P(\cdot| s,a))$ such that
\[
\sup_{\widetilde P\in\mathcal U_G(P(\cdot| s,a))}\int_{\Sspace}\sup_{a'\in\cA}|\widehat Q(y,a')-Q^*(y,a')|^2 \widetilde P(dy)\leq\int_{\Sspace}\sup_{a'\in\cA}|\widehat Q(y,a')-Q^*(y,a')|^2 \widetilde P_\delta(dy| s,a)+\delta.
\]
Let $\xi_\delta'$ be the distribution of $(S',A')$ generated by $(S,A)\sim\xi$, $S'\sim\widetilde P_\delta(\cdot| S,A)$, and $A'\sim\pi_\delta(\cdot| S')$. By the definition of admissibility, $\xi_\delta'\in\mathfrak M$. Combining the preceding inequalities yields
\[
\|\mathcal T_{G,P}\widehat Q-\mathcal T_{G,P}Q^*\|_{L^2(\xi)}^2\leq\gamma^2\|\widehat Q-Q^*\|_{L^2(\xi_\delta')}^2+2\gamma^2\delta\leq\gamma^2\Delta^2+2\gamma^2\delta.
\]
Letting $\delta\downarrow0$, we obtain $\|\mathcal T_{G,P}\widehat Q-\mathcal T_{G,P}Q^*\|_{L^2(\xi)}\leq\gamma\Delta$. Taking the supremum over $\xi\in\mathfrak M$ in the initial inequality gives
\[
\Delta\leq\sqrt{\widetilde C}\|\widehat Q-\mathcal T_{G,P}\widehat Q\|_{L^2(g)}+\gamma\Delta.
\]
Consequently, for every $\xi\in\mathfrak M$, we have
$$\|\widehat Q-Q^*\|_{L^2(\xi)}\leq\Delta\leq\frac{\sqrt{\widetilde C}}{1-\gamma}\|\widehat Q-\mathcal T_{G,P}\widehat Q\|_{L^2(g)}.$$
Squaring and taking expectations, and using $\mathcal L_G(Q^*)=0$, we obtain
$$\bE\|\widehat Q-Q^*\|_{L^2(\xi)}^2\leq\frac{\widetilde C}{(1-\gamma)^2}\bE\Big[\mathcal L_G(\widehat Q)-\mathcal L_G(Q^*)\Big].$$
Combining the preceding residual-to-value inequality with Theorem~\ref{thm:main-loss}, we obtain
\begin{align*}
&\bE\|\widehat Q_G-Q_G^*\|_{L^2(\xi)}^2\\
&\lesssim
\begin{cases}
\displaystyle\frac{\widetilde C R_{\max}^2}{\rho^4(1-\gamma)^4}(n_v^{-\frac{2\alpha}{d_s+d_a+2\alpha}}\log^7n_v+n_x^{-\frac{2\alpha}{2d_s+d_a+2\alpha}}\log^{19}n_x), & G=T,W,\\[3mm]
\displaystyle\frac{(1+\rho)\widetilde C R_{\max}^2}{\rho(1-\gamma)^4}(n_v^{-\frac{2\alpha}{d_s+d_a+2\alpha}}\log^7n_v+n_x^{-\frac{\alpha}{2d_s+d_a+2\alpha}}\log^{\frac{19}{2}}n_x), & G=C,\\[3mm]
\displaystyle\frac{\widetilde C R_{\max}^2e^{\frac{2R_{\max}}{(1-\gamma)\lambda_0}}}{\rho^2(1-\gamma)^4}(n_v^{-\frac{2\alpha}{d_s+d_a+2\alpha}}\log^7n_v+n_x^{-\frac{2\alpha}{2d_s+d_a+2\alpha}}\log^{19}n_x), & G=K.
\end{cases}
\end{align*}
Under $n_x\gtrsim n_v^{\frac{2d_s+d_a+2\alpha}{d_s+d_a+2\alpha}}$, applying Theorem~\ref{thm:main-loss}(\ref{item:main-rate-n}) to the preceding residual-to-value inequality, we obtain the stated rates in terms of $n_v$.
Under the allocation $n_v\lesssim n_x\lesssim n_v^{\frac{2d_s+d_a+2\alpha}{d_s+d_a+2\alpha}}$, applying Theorem~\ref{thm:main-loss}(\ref{item:main-rate-total}) to the same inequality, we obtain the stated rates in terms of $\widetilde n=n_v+n_x$.
This completes the proof.
\end{proof}

\section{Proof of Theorem~\ref{thm:main-lower}}\label{sec:main-lower}\label{app:lower}\label{sub:continuous-lower-proof}
\begin{proof}
Write $\widetilde n=n_x+n_v$ and take $g\equiv1$ and $r(s,a)=Rs_1$. The reward is affine, has a ReLU representation on $\mathcal Z$, and belongs to every finite-order H\"older class with a suitable fixed radius. Choose nonnegative $\phi_-,\phi_+\in C_c^\infty((0,1)^{d_s})$ with integral one and supports contained in $\{0<y_1<\frac{1}{4}\}$ and $\{\frac{1}{2}<y_1<\frac{3}{4}\}$, respectively. Define
$$\kappa=\int_{\Sspace}y_1[\phi_+(y)-\phi_-(y)]\dd y>0,~~\phi=\frac{\phi_+-\phi_-}{\kappa}.$$
By these normalizations, we have
$$\int_{\Sspace}\phi\dd y=0,~~\int_{\Sspace}y_1\phi(y)\dd y=1,~~\int_{\Sspace}\phi(y)r(y)\dd y=R.$$
Fix a closed rectangle $D$ with nonempty interior contained in $\{\frac{5}{16}<s_1<\frac{7}{16}\}\times(0,1)^{d_s-1}\times(0,1)^{d_a}$. For sufficiently small $\tau>0$, choose $J_\tau\asymp\tau^{-(d_s+d_a)}$ cubes $C_j=z_j+[0,\tau]^{d_s+d_a}\subset D$, separated by distance at least $\tau$. Let $\psi\in C_c^\infty((0,1)^{d_s+d_a})$ be nonconstant with $0\le\psi\le1$. For $\theta\in\{0,1\}^{J_\tau}$, set
$$u_\theta(z)=a\tau^\alpha\sum_{j=1}^{J_\tau}\theta_j\psi\left(\frac{z-z_j}{\tau}\right),~~p_\theta(y\mid z)=1+u_\theta(z)\phi(y),$$
where $a>0$ is fixed, independently of $\tau$ and the sample sizes, and satisfies $a\le\frac{1}{8}$ and $a\|\phi\|_\infty\le\frac{1}{2}$. By disjoint supports and normalization, we obtain
$$\int_{\Sspace}p_\theta(y\mid z)\dd y=1,~~\frac12\le p_\theta(y\mid z)\le\frac32,~~\|u_\theta\|_\infty\le a\tau^\alpha.$$
Write $\alpha=k+u$, where $k\in\mathbb N_0$ and $u\in(0,1]$. By differentiating the rescaled bumps, we obtain
$$\|\partial_z^\xi u_\theta\|_\infty\lesssim a\tau^{\alpha-|\xi|},~~|\xi|\le k+1.$$
For $|\xi|=k$, the derivative bound of order $k+1$ and the uniform bound of order $k$ hold for the smooth zero extensions on $\mathbb R^{d_s+d_a}$. Hence, for $z\ne z'$, we have
\begin{align*}
|\partial_z^\xi u_\theta(z)-\partial_z^\xi u_\theta(z')|&\lesssim a\min\{\tau^u,\tau^{u-1}\|z-z'\|\}\\
&\le Ca\|z-z'\|^u.
\end{align*}
Using $\tau\le1$, the fixed smooth function $\phi$, and the product rule, we obtain uniform bounds for all derivatives of $p_\theta$ through order $k$ and for the $u$-H\"older seminorms of its order-$k$ derivatives in $(y,z)$. Thus, we obtain $p_\theta\in\mathcal H^\alpha([0,1]^{2d_s+d_a},\Sigma)$ for a fixed $\Sigma$. The support of $\phi$ is compactly contained in the state interior, so $p_\theta=1$ on a fixed next-state boundary band. The constant extension satisfies Assumption~\ref{ass:direct-cdm}(iii). Together with normalization and the density bounds, these estimates verify Assumption~\ref{ass:direct-cdm}(i)--(iii), uniformly in $\theta$, $\tau$, and $\widetilde n$.
Define
\begin{gather*}
U_\theta(s)=\max_{a'\in\Aspace}u_\theta(s,a'),~~c_\theta=\frac{R\{\frac{1}{2}-\rho+\frac{\rho^2}{2}+\gamma\int_{\Sspace}U_\theta(s)\dd s\}}{1-\gamma},\\
Q_\theta(s,a')=Rs_1+\gamma c_\theta+\gamma R u_\theta(s,a'),~~v_\theta(s)=Rs_1+\gamma c_\theta+\gamma R U_\theta(s).
\end{gather*}
Since the perturbations vanish at boundary actions, we have $0\le U_\theta\le a\tau^\alpha$. Using $\rho<\frac{1}{4}$, $a\le\frac{1}{8}$, and the state support of the perturbations, we obtain
\begin{gather*}
0<c_\theta\le\frac{5B}{8},~~v_\theta=\max_{a'}Q_\theta(\cdot,a'),\\
\min_{\Sspace}v_\theta=\gamma c_\theta,~~\max_{\Sspace}v_\theta=R+\gamma c_\theta,~~0\le Q_\theta\le v_\theta\le B.
\end{gather*}
In particular, on the state support of $U_\theta$, we have $Rs_1+\gamma R U_\theta(s)\le\frac{9R}{16}< R(1-\rho)$. Outside this support, $v_\theta(s)=Rs_1+\gamma c_\theta$. Put $H_\rho=\{y\in\Sspace:y_1\ge1-\rho\}$ and $t_\theta=R(1-\rho)+\gamma c_\theta\in[0,B]$. By the support of $\phi$, we have
$$P_{\theta,z}(H_\rho)=\rho,~~P_{\theta,z}[v_\theta-t_\theta]_+=R\int_{1-\rho}^1[y_1-(1-\rho)]\dd y_1=\frac{R\rho^2}{2}.$$
Using \eqref{eq:dual-T}, we obtain
\begin{align*}
\mathcal R_{T,P_{\theta,z}}v_\theta&\ge P_{\theta,z}\min(v_\theta,t_\theta)-\rho(t_\theta-\gamma c_\theta)\\
&=P_{\theta,z}v_\theta-\frac{R\rho^2}{2}-R\rho(1-\rho)=P_{\theta,z}v_\theta-R(\rho-\frac{\rho^2}{2}).
\end{align*}
Choose $y_0\in\Sspace$ with $(y_0)_1=0$ and define $\nu_{\theta,z}=P_{\theta,z}|_{H_\rho^c}+\rho\delta_{y_0}$. By $v_\theta(y_0)=\gamma c_\theta$ and absolute continuity of $P_{\theta,z}$, we have
\begin{gather*}
\nu_{\theta,z}(\Sspace)=1,~~\TV(\nu_{\theta,z},P_{\theta,z})=\rho,\\
\nu_{\theta,z}v_\theta=P_{\theta,z}v_\theta-R\int_{1-\rho}^1y_1\dd y_1=P_{\theta,z}v_\theta-R(\rho-\frac{\rho^2}{2}).
\end{gather*}
Combining the feasible law with the dual bound, we obtain $\mathcal R_{T,P_{\theta,z}}v_\theta=P_{\theta,z}v_\theta-R(\rho-\frac{\rho^2}{2})$. The supports of $\phi$ and $U_\theta$ are disjoint, so $\int\phi v_\theta=R$. By the definition of $c_\theta$, we obtain
\begin{align*}
P_{\theta,z}v_\theta-R(\rho-\frac{\rho^2}{2})&=\frac{R}{2}+\gamma c_\theta+\gamma R\int U_\theta(s)\dd s+R u_\theta(z)-R(\rho-\frac{\rho^2}{2})\\
&=c_\theta+R u_\theta(z),\\
\mathcal T_{T,P_\theta}Q_\theta(z)&=r(z)+\gamma c_\theta+\gamma R u_\theta(z)=Q_\theta(z).
\end{align*}
By Lemma~\ref{lem:nonexpansive} and uniqueness of the discounted fixed point, we have $Q_{T,P_\theta}^*=Q_\theta$. Using the derivative bounds for $u_\theta$, the affine reward, and $c_\theta\le\frac{5B}{8}$, we obtain $Q_\theta\in\mathcal H^\alpha(\mathcal Z,\Sigma_Q)$ for a fixed $\Sigma_Q$ independent of $\theta$ and $\tau$. Let $M_\theta$ denote the MDP with transition kernel $P_\theta$ and the common reward $r$. Hence, we have $M_\theta\in\mathfrak E_{\alpha,T}$.
For sufficiently large $J_\tau$, choose a set $\Theta_\tau\subset\{0,1\}^{J_\tau}$ containing zero such that
$$\log|\Theta_\tau|\ge \frac{J_\tau}{8},~~d_H(\theta,\theta')\ge \frac{J_\tau}{4}~~(\theta\ne\theta'),$$
where $d_H$ is Hamming distance. To verify this choice, successively select binary vectors, starting with zero, and remove the Hamming ball of radius $\lfloor \frac{J_\tau}{4}\rfloor$ around each selected vector. Each ball contains at most $\exp[J_\tau h(\frac{1}{4})]$ vectors, where $h(q)=-q\log q-(1-q)\log(1-q)$. By $\log2-h(\frac{1}{4})>\frac{1}{8}$, we obtain the stated cardinality and separation.
Put $\mu_\psi=\int_{[0,1]^{d_s+d_a}}\psi(t)\dd t$ and $\sigma_\psi^2=\int_{[0,1]^{d_s+d_a}}[\psi(t)-\mu_\psi]^2\dd t>0$. For $\theta\ne\theta'$, write $\Delta_{\theta,\theta'}=Q_\theta-Q_{\theta'}$ and let $\overline\Delta_j=\tau^{-(d_s+d_a)}\int_{C_j}\Delta_{\theta,\theta'}(z)\dd z$. Subtracting the local mean removes $\gamma(c_\theta-c_{\theta'})$. Using disjoint bump supports, we obtain
\begin{align*}
\|Q_\theta-Q_{\theta'}\|_{L^2(g)}^2&\ge\sum_{j=1}^{J_\tau}\int_{C_j}|\Delta_{\theta,\theta'}(z)-\overline\Delta_j|^2\dd z\\
&=\gamma^2R^2a^2\tau^{2\alpha}\sum_{j=1}^{J_\tau}(\theta_j-\theta_j')^2\int_{C_j}\left[\psi\left(\frac{z-z_j}{\tau}\right)-\mu_\psi\right]^2\dd z\\
&=\gamma^2R^2a^2\sigma_\psi^2\tau^{2\alpha+d_s+d_a}d_H(\theta,\theta')\gtrsim\gamma^2R^2\tau^{2\alpha}.
\end{align*}
Consequently, for a fixed $c_1>0$, we have $\|Q_\theta-Q_{\theta'}\|_{L^2(g)}\ge2c_1\gamma R\tau^\alpha$ for distinct elements of $\Theta_\tau$.
Let $\mathbb P_\theta$ be the law of one observed transition $(Z,Y)$. The baseline satisfies $p_0(y\mid z)=1$. Using $\log t\le t-1$, normalization, and disjoint supports, we obtain
\begin{align*}
\KL(\mathbb P_\theta\Vert\mathbb P_0)&\le\int_{\mathcal Z}\int_{\Sspace}[p_\theta(y\mid z)-1]^2\dd y\dd z\\
&=\|\phi\|_{L^2(\Sspace)}^2\int_{\mathcal Z}u_\theta(z)^2\dd z\\
&=a^2\tau^{2\alpha+d_s+d_a}\|\phi\|_{L^2(\Sspace)}^2\|\psi\|_{L^2([0,1]^{d_s+d_a})}^2\sum_j\theta_j\lesssim a^2\tau^{2\alpha}.
\end{align*}
The two complete batches contain $\widetilde n$ independent transitions. By additivity of relative entropy, we obtain
$$\KL(\mathbb P_\theta^{\otimes\widetilde n}\Vert\mathbb P_0^{\otimes\widetilde n})=\widetilde n\KL(\mathbb P_\theta\Vert\mathbb P_0)\lesssim\widetilde n a^2\tau^{2\alpha}.$$
Let $\mathbb Q_\theta$ be the joint law of the complete data and any auxiliary draws, fitted-model samples, and estimator randomization. These additional variables are generated by a common conditional probability kernel given the data. By the relative-entropy chain rule, we obtain $\KL(\mathbb Q_\theta\Vert\mathbb Q_0)=\KL(\mathbb P_\theta^{\otimes\widetilde n}\Vert\mathbb P_0^{\otimes\widetilde n})$.
Choose $\tau=c_\tau\widetilde n^{-\frac{1}{2\alpha+d_s+d_a}}$ with a sufficiently small fixed $c_\tau>0$. Using $\log|\Theta_\tau|\gtrsim\tau^{-(d_s+d_a)}$, we obtain
$$\frac{1}{|\Theta_\tau|}\sum_{\theta\in\Theta_\tau}\KL(\mathbb Q_\theta\Vert\mathbb Q_0)\lesssim\widetilde n a^2\tau^{2\alpha}\le\frac1{16}\log|\Theta_\tau|.$$
Let $V$ be uniform on $\Theta_\tau$ and, conditionally on $V=\theta$, let the augmented observation $\mathsf X$ have law $\mathbb Q_\theta$. Write $\overline{\mathbb Q}=|\Theta_\tau|^{-1}\sum_\theta\mathbb Q_\theta$. By the relative-entropy decomposition, we have
\begin{align*}
\frac1{|\Theta_\tau|}\sum_\theta\KL(\mathbb Q_\theta\Vert\mathbb Q_0)&=\frac1{|\Theta_\tau|}\sum_\theta\KL(\mathbb Q_\theta\Vert\overline{\mathbb Q})+\KL(\overline{\mathbb Q}\Vert\mathbb Q_0)\\
&=I(V;\mathsf X)+\KL(\overline{\mathbb Q}\Vert\mathbb Q_0)\ge I(V;\mathsf X).
\end{align*}
For any estimator $\widehat Q_T$, choose $\widehat V$ as a nearest element of $\{Q_\theta:\theta\in\Theta_\tau\}$ in $L^2(g)$, with a fixed tie rule. By the pairwise separation and Fano's inequality, we obtain, for sufficiently large $\widetilde n$,
\begin{align*}
\sup_{\theta\in\Theta_\tau}\Pr_\theta\left(\|\widehat Q_T-Q_\theta\|_{L^2(g)}\ge c_1\gamma R\tau^\alpha\right)&\ge\Pr(\widehat V\ne V)\\
&\ge1-\frac{I(V;\mathsf X)+\log2}{\log|\Theta_\tau|}\\
&\ge\frac{15}{16}-\frac{\log2}{\log|\Theta_\tau|}\ge\frac12.
\end{align*}
Using $H(V)=\log|\Theta_\tau|$ and the entropy bound $H(V\mid\mathsf X)\le\log2+\Pr(\widehat V\ne V)\log|\Theta_\tau|$, we obtain the displayed Fano bound. Using $\E X^2\ge t^2\Pr(X\ge t)$ for $X\ge0$, we obtain
\begin{align*}
\sup_{M\in\mathfrak E_{\alpha,T}}\E_M\|\widehat Q_T-Q_{T,M}^*\|_{L^2(g)}^2&\ge\sup_{\theta\in\Theta_\tau}\E_\theta\|\widehat Q_T-Q_\theta\|_{L^2(g)}^2\\
&\ge\frac{c_1^2\gamma^2R^2\tau^{2\alpha}}2\gtrsim\gamma^2R^2\widetilde n^{-\frac{2\alpha}{2\alpha+d_s+d_a}}.
\end{align*}
Estimators of infinite risk satisfy the same lower bound. Using $\E X\ge t\Pr(X\ge t)$ in the same probability bound, we also obtain a lower bound of order $\widetilde n^{-\frac{\alpha}{d_s+d_a+2\alpha}}$ for the expected $L^2(g)$ estimation error. Taking the infimum over estimators, we obtain \eqref{eq:lower-risk}. Since the maximum of the four squared losses dominates the TV squared loss for every realization, we obtain the joint bound over the same class.
\end{proof}

\section{Auxiliary Lemmas}\label{app:auxiliary}
\begin{lemma}[Lemma 6.1 %in the supplementary material 
of \cite{jiao2025}]\label{lem:relu-holder-approximation}
Let $f\in\mathcal H^\varsigma([0,1]^d,\Sigma)$, where $\Sigma>0$ is fixed and $\varsigma=s+r$ with $s\in\mathbb N_0$ and $r\in(0,1]$. For every $\epsilon\in(0,1)$, there exists a ReLU DNN $\psi$ with depth $\mathcal D=O(\log(1/\epsilon))$, size $\mathcal C=O(\epsilon^{-d/\varsigma}\log(1/\epsilon))$, and parameter bound $\mathcal B=O(\epsilon^{-d/\varsigma})$ such that
$$\|f-\psi\|_\infty\le\epsilon.$$
\end{lemma}

\begin{lemma}[Lemma 20 of \cite{feng2024deep}]\label{lem:NBound}
	Let $\mathcal{F}$ be the ReLU DNNs with width $\mathcal{W}$, depth $\mathcal{D}$, and size $\mathcal C$. Assume that the parameters of $\mathcal{F}$ are bounded by a constant $\mathcal{B}>0$. Then, for each $\delta > 0$,
	$$
	\log\mathcal{N}(\mathcal{F},~\delta,~\|\cdot\|_{\infty})\leq\mathcal{O}(\mathcal C\mathcal{D}\log(\mathcal{B}\mathcal{W}\mathcal{D}/\delta)).
	$$
\end{lemma}

\begin{lemma}[Theorem 4.2 of \cite{chen2026diffusion}]\label{lem:cdm-p-error}
Suppose that Assumption~\ref{ass:direct-cdm} holds. For sufficiently large $n_x$, set
\[
N=\lfloor n_x^{\frac{1}{2d_s+d_a+2\alpha}}\rfloor+1,\quad T=\alpha\log N,\quad m_x=n_x^{\frac{(2d_s+d_a+12\alpha)(\alpha\wedge1)+4\alpha}{(2d_s+d_a+2\alpha)(\alpha\wedge1)}}.
\]
Use $m_x$ auxiliary samples in the score estimator $\widehat{\boldsymbol{s}}$ and choose an Euler grid satisfying
\[
\max_{0\leq k\leq K-1}(t_{k+1}-t_k)=\mathcal O\left(\min\Big\{\Delta_{n_x},n_x^{-\frac{10\alpha(\alpha\wedge1)+4\alpha}{(2d_s+d_a+2\alpha)(\alpha\wedge1)}}\Big\}\right),
\]
where $\Delta_{n_x}$ controls the score-loss discretization error. For $Z\sim g(z)\dd z$ independent of $\bD_x$ and $\bA$, the induced conditional law $\widehat P_Z$ satisfies
\[
\mathbb{E}_{\bD_x,\bA,Z}\big[\TV^2(\widehat P_Z,P_Z)\big]\lesssim n_x^{-\frac{2\alpha}{2d_s+d_a+2\alpha}}\log^{19}n_x.
\]
\end{lemma}

\bibliographystyle{spbasic}
\bibliography{references}
\end{document}